\documentclass{article} 
\usepackage{arxiv,times}

\usepackage{amsmath,amsfonts,bm}

\def\eqref#1{equation~\ref{#1}}

\def\1{\bm{1}}

\DeclareMathAlphabet{\mathsfit}{\encodingdefault}{\sfdefault}{m}{sl}
\SetMathAlphabet{\mathsfit}{bold}{\encodingdefault}{\sfdefault}{bx}{n}

\DeclareMathOperator*{\argmin}{arg\,min}

\usepackage[pagebackref=true]{hyperref}
\newcommand{\blank}{\underline{\hspace{1.5em}}}
\usepackage{url}
\usepackage{enumitem}
\usepackage{graphicx}
\usepackage{amsthm}

\usepackage{tabularx}
\usepackage{booktabs}
\usepackage{float}
\usepackage{multirow}
\usepackage{mathtools}
\usepackage[noabbrev]{cleveref}
\usepackage{caption}
\usepackage{subcaption}
\usepackage{varwidth}
\usepackage{array}
\usepackage{wrapfig}
\usepackage{amsmath,amssymb,amsthm}
\usepackage[noabbrev]{cleveref}
\usepackage[most]{tcolorbox}
\definecolor{keylavender}{RGB}{245,245,250}
\usepackage{aliascnt} 
\newaliascnt{proposition}{theorem}
\newtheorem{proposition}[proposition]{Proposition}
\aliascntresetthe{proposition}
\tcolorboxenvironment{proposition}{enhanced, breakable, colback=keylavender, boxsep=6pt, colframe=keylavender, boxrule=0pt, arc=5pt, left=3pt, right=3pt, top=0pt, bottom=0pt, before skip=8pt, after skip=8pt}
\tcbset{common/.style={
  enhanced, breakable,
  boxsep=6pt, left=8pt, right=8pt, top=6pt, bottom=6pt,
  before skip=8pt, after skip=8pt,
  arc=10pt
}}
\newtcolorbox{lavenderbox}{
  common,
  colback=keylavender,
  colframe=keylavender,
  boxrule=0pt,
  arc=5pt,
  left=3pt, right=3pt, top=0pt, bottom=0pt
}
\usepackage{amsmath,amssymb,amsthm}
\usepackage{fvextra}
\usepackage[T1]{fontenc}
\usepackage{wasysym}

\usepackage{listings}

\usepackage{newfloat}
\DeclareFloatingEnvironment[fileext=lol,placement={tbp},name=Listing]{listing}
\definecolor{pygkw}{HTML}{008000}
\definecolor{pygcomment}{HTML}{3D7B7B}
\definecolor{pygstring}{HTML}{BA2121}
\lstdefinestyle{pydefault}{
    language=Python,
    basicstyle=\ttfamily\tiny,
    keywordstyle=\color{pygkw}\bfseries,
    commentstyle=\color{pygcomment}\itshape,
    stringstyle=\color{pygstring},
    showstringspaces=false,
    columns=fullflexible,
    keepspaces=true,
    breaklines=true,
    frame=none,
    aboveskip=0pt,
    belowskip=0pt,
}

\tcbuselibrary{listings}
\newtcblisting{promptbox}[1]{%
    enhanced, breakable, listing only,
    listing options={
        basicstyle=\ttfamily\scriptsize,
        breaklines=true,
        columns=fullflexible,
        keepspaces=true,
        breakindent=0pt,
    },
    colback=gray!4, colframe=gray!55, coltitle=black, colbacktitle=gray!18, fonttitle=\footnotesize\bfseries, title={#1}, boxrule=0.4pt, arc=1.5mm, left=2mm, right=2mm, top=1mm, bottom=1mm,
}

\renewcommand*{\backref}[1]{}
\renewcommand*{\backrefalt}[4]{\ifcase#1\relax\or(page #2)\else(pages #2)\fi}

\AddToHook{cmd/appendix/before}{%
    \crefalias{section}{appendix}%
    \crefalias{subsection}{appendix}
}
\renewcommand{\eqref}[1]{\Cref{#1}}
\crefformat{equation}{(#2#1#3)}
\Crefformat{equation}{(#2#1#3)}
\crefrangeformat{equation}{(#3#1#4)--(#5#2#6)}
\Crefrangeformat{equation}{(#3#1#4)--(#5#2#6)}
\crefmultiformat{equation}{(#2#1#3)}{ and~(#2#1#3)}{, (#2#1#3)}{, and~(#2#1#3)}
\Crefmultiformat{equation}{(#2#1#3)}{ and~(#2#1#3)}{, (#2#1#3)}{, and~(#2#1#3)}
\crefname{listing}{listing}{listings}
\Crefname{listing}{Listing}{Listings}

\title{Why Does Rewriting Pretraining Data\\Improve Generalization?}

\author{%
\parbox{\linewidth}{
Jiyun Park$^1$\thanks{Equal contribution $^\ddag$Equal advising $^\dag$Work partially done while visiting the Global AI Frontier Lab at NYU.}\hspace{1.4em}
Jinwoo Kim$^1$\footnotemark[1]\hspace{0.5em}$^\dag$\hspace{1em}
Kyungbin Min$^1$\hspace{1em}
Hoyeon Chang$^1$\hspace{1em}
Sohee Yang$^2$\\
Kyunghyun Cho$^3$$^\ddag$\hspace{1em}
Seunghoon Hong$^1$$^\ddag$
}\vspace{0.1cm}\\
$^1$KAIST\hspace{1em}
$^2$UCL\hspace{1em}
$^3$NYU
}

\iclrarxivcopy
\begin{document}

\maketitle

\begin{abstract}
Language models are increasingly pretrained on synthetic rewrites of human text, which can improve downstream generalization.
This gain is puzzling, as rewriting models often benefit substantially larger learners even on capabilities they do not themselves possess.
In this paper, we present an explanation of this phenomenon through a \textbf{rewriting-pretraining gap}.
We formalize simple rewriting as a short program that transformer models can easily learn and generalize to unseen inputs.
Applying these transformations to the data changes the prediction problems encountered during pretraining, increasing the computationally bounded information accessible to the learner and inducing new representations useful for downstream tasks.
We formalize this mechanism using algorithmic information theory and validate its predictions in controlled experiments.
Our explanation further predicts that rewriting need not preserve the factual content of data.
Consistent with this prediction, we show that a fictional rewrite improves compositional generalization on a challenging two-hop knowledge task.\footnote{Code is available at \url{https://github.com/uxhif/rewriting}.}
\end{abstract}

\section{Introduction}
\label{sec:introduction}

Today's large language models are pretrained on vast corpora of human-authored text~\citep{radford2018improving}.
As available computational resource outpaces the supply of human data, model-generated synthetic data are becoming increasingly important for pretraining~\citep{villalobos2024position}.
One effective approach is to use existing models to rewrite human text, changing its linguistic form or style while preserving its underlying content~\citep{maini2024rephrasing,su2025nemotron,niklaus2026can}.
Pretraining on such rewritten data has been empirically shown to improve downstream generalization~\citep{kang2025demystifying,maini2025beyondweb,team2025kimi}.
This raises our central question: \emph{Why does rewriting data with one language model improve the pretraining of another?}

{\color{black}
Many standard explanations from machine learning fail to account for this phenomenon.
One natural view is knowledge distillation~\citep{hinton2015distilling}, in which the predictive behavior of the rewriting model is transferred to the learner.
However, this view does not explain why relatively small rewriting models can suffice, or even outperform larger ones, when improving substantially larger learners~\citep{maini2025beyondweb}.
Beyond the transfer of existing knowledge, one might consider the acquisition of new knowledge. Yet the data processing inequality~\citep{shannon1948mathematical} implies that learning and applying a rewriting cannot add Shannon information beyond what was already present in human data~\citep{finzi2026entropy}.

Other possible views include data augmentation and self-supervised learning, but they remain insufficient as their effectiveness depends on how well invariance induced by their augmentation group align with the downstream task
~\citep{dao2019kernel, chen2020group, balestriero2022contrastive, johnson2022contrastive}.
Moreover, empirical evidence suggests that task alignment is not necessarily optimal for rewriting, as rewritings that are stylistically unrelated to a downstream task can be more beneficial than task-aligned ones~\citep{allen2023physics,niklaus2026can}. Together, these aspects make the benefits of synthetic rewriting difficult to explain from existing perspectives.
}


{\color{black}In this paper, we develop an account of the benefits of data rewriting both theoretically and empirically.}
Our explanation centers on a \textbf{rewriting-pretraining gap}: a rewriting transformation may be simple for a rewriting model to learn and apply, yet rewritten data can induce new nontrivial representations in the learner that improve downstream generalization.
We formalize this perspective via algorithmic information theory~\citep{li2008introduction,grunwald2008algorithmic} and computationally bounded information~\citep{finzi2026entropy}, and validate its predictions in controlled experiments.

\begin{figure}[t!]
    \centering
    \includegraphics[width=\linewidth]{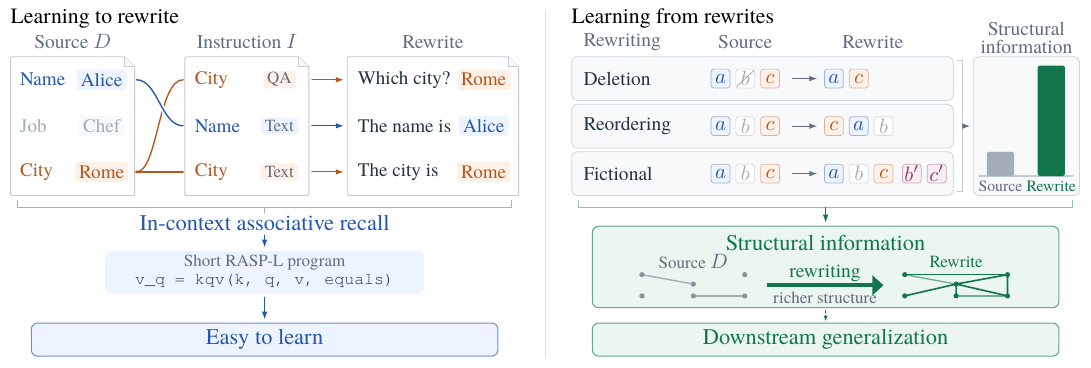}
    \caption{An illustration of rewriting-pretraining gap using a minimal model of rewriting.}
    \label{fig:overview}
\end{figure}

Our contributions are:
\begin{itemize}[leftmargin=*]
\item We characterize a broad class of simple rewritings as low-complexity sequential associative recall operations and provide a formalization supporting that transformer language models can learn these operations in a way that generalizes, and can thus serve as rewriting models.
\item We show that some such rewritings can substantially increase the computationally bounded information accessible to transformer language models pretrained on the rewritten data, by changing the encountered prediction problems and thereby inducing the learner to extract new regularities.
\item Through controlled knowledge pretraining and downstream fine-tuning experiments, we show that language models trained on human data can generalize simple rewritings to unseen inputs, and that the resulting data increase computationally bounded information and downstream generalization.
\item Unlike in standard approaches for synthetic data, our explanation also permits non-factual rewritings that alter the underlying content. We demonstrate that fictional rewritings of pretraining data can improve downstream generalization on a challenging two-hop knowledge composition task.
\end{itemize}
Our findings show how low-complexity rewritings can reshape pretraining to induce new regularities and improve generalization, advancing our understanding of synthetic data (\Cref{fig:overview}).

\section{Related work}
\label{sec:related_work}

\paragraph{Synthetic pretraining data.}
As human-produced data becomes a bottleneck in pretraining language models, model-generated synthetic data are increasingly being used.
An empirically successful approach is to use language models to rewrite available human data, altering its format or style while preserving its content.
Prior work has studied various strategies ranging from Wikipedia-style and question-answering (QA) rephrasing~\citep{maini2024rephrasing,su2025nemotron} to summarization~\citep{maini2025beyondweb} and pedagogical rewriting~\citep{niklaus2026can}, and empirically found that pretraining on rewritten data improves downstream performance.
Notably, it is known that relatively small (1--8B) rewriting models are often sufficient or better than larger (8--70B) ones~\citep{maini2025beyondweb,kang2025demystifying,niklaus2026can}, and non-QA rewriting can outperform QA rewriting on improving downstream QA tasks although stylistically less aligned~\citep{niklaus2026can,maini2024rephrasing}.

\paragraph{Knowledge pretraining.}
To study generalization and memorization in language models, prior work has used controlled corpora of factual knowledge for pretraining, followed by downstream task fine-tuning and held-out evaluation~\citep{allen2023physics,allen2023physics2,wang2024grokked}, thereby ruling out unintended exposure to evaluation data.
In this setting, prior studies have identified cases where rewriting pretraining data improves downstream generalization.
Namely, paraphrasing sentences of biographies improves knowledge extraction~\citep{allen2023physics}, and adding identity statements improves reversal~\citep{ma2026breaking} and two-hop composition~\citep{lin2026unveiling}.
Yet, each of these cases were studied in isolation, and their mechanisms were attributed to data diversity or regularization.
We base our work on this setting and present a unified explanation through algorithmic information theory.


\paragraph{In-context and parametric knowledge.}
A model can lower its training loss either by reading information from the context (``in-context'' knowledge) or by storing it in its parameters (``parametric'' knowledge).
Which of the two a model relies on depends on the training data and regime, as there is little incentive to store in the parameters what can be readily obtained from the context~\citep{chan2022data,singh2023transient,uzunoglu2026information}.
What a model encode in its parameters is therefore determined not only by what information the data contain, but also by how that information is presented during training.
We study how data rewriting affects such trade-off, covering changes in context length as well as rewrites that drop no information, such as reordering and fictional rewriting.

\paragraph{Data augmentation and invariance.}
Rewriting may be viewed as a form of data augmentation, and rephrasing indeed often preserves latent variables of a document such as its facts and relations.
Classical theories explain the benefit of augmentation through invariance, which requires the augmentation group to match the symmetries of the task~\citep{dao2019kernel,chen2020group,lyle2020benefits,tahmasebi2025generalization}.
Theories of self-supervised learning do not depend on a single labeled task. Instead, they let augmentations define a family of admissible downstream tasks, and give guarantees for every task in that family~\citep{saunshi2019theoretical,haochen2021provable,balestriero2022contrastive,dubois2022improving,johnson2022contrastive}.
Both lines of work require the downstream task to be compatible with the augmentation, in that training and test inputs share the same format and the target is invariant under the augmentation.
In pretraining, however, rewrites are applied to unstructured text while generalization is expected on tasks of a different form.
Moreover, fictional rewrites alter the underlying facts and still improve generalization, which invariance does not account for.
A different account is therefore needed to fully explain the benefit of rewriting.

\section{Preliminaries}
\label{sec:preliminaries}

In this section, we introduce the key preliminaries in algorithmic information theory and refer to \citet{grunwald2008algorithmic} and \citet{finzi2026entropy} for details.
All logarithms are in base two.

\paragraph{MDL principle.}
The minimum description length (MDL) principle~\citep{rissanen2004minimum,grunwald2007minimum} is a theoretical criterion for model selection.
It views learning as extracting regularities from data to compress the data losslessly,
{\color{black} therefore models that capture regularities better can describe data more compactly. When a probabilistic model $p$ serves as such a compressor, the data ${\bf x}$ can be described by two parts: a model $p$, and the data encoded using the model, which takes $\lceil-\log p({\bf x})\rceil$ bits by Shannon coding theorem.}
MDL states that among a given set $\mathcal{P}$ of learned models, the best model $p^\star$ minimizes the two-part description length of the data,
\begin{equation}\label{eq:mdl}
    p^\star = \argmin_{p\in \mathcal{P}} L({\bf x}, p),\qquad 
    L({\bf x}, p) = |p| - \log p({\bf x}),
\end{equation}
where $|p|$ is the number of bits needed to encode a model. At equally good likelihoods (i.e. data compression), MDL favors shorter model code, embodying Occam's razor~\citep{solomonoff1964formal}.

\paragraph{Computationally bounded information.}
In the two-part codelength $L({\bf x}, p)$ \Cref{eq:mdl}, $|p|$ measures information content that the model has learned to compress the data, and $- \log p({\bf x})$ measures remaining incompressibility in the data.
By limiting the model class $\mathcal{P}$ to a set of computationally bounded probabilistic models,
the codelength $|p^\star|$ of the best model $p^\star$ can be interpreted as structural information content in the data accessible to the models in $\mathcal{P}$, called epiplexity~\citep{finzi2026entropy} and denoted $S({\bf x})$.
Epiplexity can increase under deterministic processing, offering a suitable notion of information for synthetic data.

Since deep learning models are overparameterized, directly encoding a model $p$ to estimate $|p|$ ends up producing excessively large codelengths.
Instead, prequential codes~\citep{dawid1984present} that measure the two-part codelength \Cref{eq:mdl} achieve efficient codelength by avoiding separately encoding the model~\citep{blier2018description}.
We can then estimate model codelength by subtracting the data cost,
\begin{equation}\label{eq:heuristic}
    |p|=L({\bf x},p) - (-\log p({\bf x})),
\end{equation}
following prior work~\citep{zhang2020measuring,whitney2020evaluating,donoway2026excess,finzi2026entropy}.
We detail this procedure in practical settings in the next paragraph.

\paragraph{Prequential estimation.}
Let $\mathcal{P} = \{p_\theta\}$ be model class and ${\bf x} = ({\bf x}_i)_{i=1}^n$ be dataset where ${\bf x}_i\sim \mu$.
To measure the codelength of a learned model together with data, we imagine a communication game where a sender observes a stream of training data and must communicate them to a receiver. From a shared initialization $p_{\theta_0}$ and training algorithm $\mathsf{Train}$, the sender encodes each ${\bf x}_i$ using $p_{\theta_{i-1}}$ trained on all past data ${\bf x}_{1:i-1}$.
The receiver reconstructs each data using a model trained on all previously reconstructed data, allowing model and data to be described without explicitly encoding the model:
\begin{equation}\label{eq:preq}
    L_\text{preq}({\bf x}, p_\theta) = \sum_{i=1}^n - \log p_{\theta_{i-1}}({\bf x}_i),
    \qquad \theta_i = \mathsf{Train}(\theta_{i-1},{\bf x}_i),\qquad \theta = \theta_n.
\end{equation}
In practice, we employ block coding, detailed in \Cref{app:block-epi}.
Then, to estimate learned structural information $|p_\theta|$ like in \Cref{eq:heuristic}, we subtract the codelength of test dataset ${\bf y} = ({\bf y}_j)_{j=1}^n$ where ${\bf y}_j\sim \mu$:
\begin{equation}\label{eq:epiplexity}
    |p_\theta| \approx \widehat{S}({\bf x})\coloneqq L_\text{preq}({\bf x}, p_\theta) - (-\log p_\theta({\bf y})),\qquad -\log p_\theta({\bf y}) = \sum_j -\log p_\theta({\bf y}_j).
\end{equation}
Here, using test data is crucial to avoid counting memorized sampling noise as learned information \citep{zhang2020measuring}. Subtracting this codelength from that of both the model and data, prequential epiplexity $\widehat{S}({\bf x})$ gives an estimate of learned regularities that can be used to compresses the data.

\section{Learning to rewrite}
\label{sec:learning-to-rewrite}

Our central hypothesis, the rewriting-pretraining gap, consists of two parts: (i) many rewriting transformations are simple for a language model to learn and apply, and (ii) yet, rewritten data may induce novel generalizable representation in the learner language model.
In this section, we formalize the first argument through the MDL principle \Cref{eq:mdl}.
Our argument is summarized as follows:

\fbox{\parbox{\dimexpr\textwidth-2\fboxsep-2\fboxrule\relax}{%
\emph{Rewritings can be often viewed as a sequence of in-context recall followed by template filling, which are simple to represent by transformer language models and therefore easy to learn.}
}}

\newcommand{\rewriteentry}[2]{%
  #1\par
  {\fontsize{8pt}{9pt}\selectfont\citep{#2}}%
}

\begin{table}[t!]
\centering
\fontsize{8pt}{9pt}\selectfont
\renewcommand{\arraystretch}{0.9}
\setlength{\tabcolsep}{0pt}
\caption{Excerpts of prompts for the considered rewritings. Full details in \Cref{app:existing-prompt}.}
\label{tab:prompts}
\begin{tabularx}{\linewidth}{
  @{}
  >{\raggedright\arraybackslash}p{0.2\linewidth}
  >{\raggedright\arraybackslash}X
  @{}
}
\toprule
Rewriting & Prompt \\
\midrule
\rewriteentry{Wikipedia}{maini2024rephrasing} &
``For the following paragraph give me a diverse paraphrase of the same in high quality English language as in sentences on Wikipedia.'' \\
\addlinespace[0.3em]
\rewriteentry{Wikipedia}{kang2025demystifying} &
``For the following document, regardless of its original content or formatting, write a full article of
the same content in high quality English language as in texts on Wikipedia...'' \\
\addlinespace[0.3em]
\rewriteentry{QA}{kang2025demystifying} &
``For the following document... convert it into a comprehensive list of question-answer pairs... where questions and answers cover complete information of the original document.'' \\
\addlinespace[0.3em]
\rewriteentry{QA}{niklaus2026can} &
``Rewrite the document as a comprehensive FAQ... Order questions logically from foundational to advanced... Ensure the FAQ works as a standalone document.'' \\
\addlinespace[0.3em]
\rewriteentry{Summarization}{niklaus2026can} &
``Summarize the following text. Write a standalone summary without referencing the text.'' \\
\bottomrule
\end{tabularx}
\end{table}

\paragraph{Motivation.}
If unrestricted, rewritings can execute arbitrary computable functions~\citep{qiu2025ask} which is clearly too broad.
We thus focus our analysis to known cases where relatively smaller rewriting models compete with larger ones in improving downstream task performance by rewriting pretraining data, which constitute some of the most counterintuitive observations (\Cref{sec:introduction}).
These include Wikipedia-style rewriting~\citep{maini2024rephrasing,kang2025demystifying}, QA rewriting~\citep{kang2025demystifying,niklaus2026can}, and summarization~\citep{niklaus2026can}, shown in \Cref{tab:prompts}.

The rewritings share a common structure, as the source document provides most of the meaningful content, while the rewriting model changes how that content is presented.
We can therefore view these transformations as in-context recall coupled with restructuring, where the model retrieves relevant information from the source and expresses it in the requested form.
This aligns naturally with attention mechanism, which provides circuitry for selecting and routing information already in the context~\citep{elhage2021mathematical,akyurek2024context}.
Moreover, the same transformation can be reused across documents with different subject matter, suggesting that learning to rewrite may require acquiring small circuits that broadly generalize to unseen inputs.
This intuition motivates a minimal model through which we connect the representational simplicity of rewriting to its learnability.

\paragraph{Minimal model of rewriting.}
Motivated by the aforementioned properties, we model rewriting as retrieving facts from a source document in context and expressing them in prescribed forms.
{\color{black}
For this, we assume that the source is represented as a sequence of field-value pairs,
}
\begin{equation}
    {\bf x} = (\phi_1, v_1, \phi_2, v_2, ..., \phi_n, v_n).
\end{equation}
where the fields $\phi$ and values $v$ are from finite vocabularies. For example, a document about a person can be modeled as
$(\texttt{name},\texttt{Alice},\texttt{age},\texttt{30})$.
We assume that each field appears at most once in the source, although values may repeat.
We represent a rewriting instruction as a sequence
\begin{equation}
    I = (\psi_1,s_1, \psi_2,s_2, ..., \psi_N,s_N),
\end{equation}
where each $\psi$ is a field present in ${\bf x}$, and each $s$ is a style from a finite set, which could be for instance the declarative style of Wikipedia-style rewriting or the question-answer style of
QA rewriting mentioned above.
We assume that the pairs $(\psi,s)$ are distinct, allowing the same field to be requested in different styles.
The desired output is
\begin{equation}\label{eq:toy_rewrite}
    \mathsf{rewrite}({\bf x}, I) = (t_{\psi_1,s_1}, v_{\psi_1}, ..., t_{\psi_N,s_N}, v_{\psi_N}),
\end{equation}
where $v_\psi$ is the value associated with the field $\psi$, and $t_{\psi,s}$ denotes a template symbol that expresses the required field $\psi$ and style $s$.
We assume that fields, values, instruction, and template use disjoint vocabularies.
Returning to the example document $(\texttt{name},\texttt{Alice},\texttt{age},\texttt{30})$,
requesting all fields in the declarative style yields ``Her name is Alice. Her age is 30.'',
similarly as in Wikipedia-style, while QA style could yield
``What is her name? Alice. How old is she? 30.''
In addition, requesting only selected fields abstracts the selective aspect of summarization.
In every case, rewriting reuses given information while changing its selection, order, or presentation.

\paragraph{MDL principle and learnability.}
We now connect our minimal model of rewriting to the computational structure of transformers.
For this, we use RASP-L~\citep{zhou2024algorithms,weiss2021thinking}, a programming language that expresses computations through attention mechanism and local tokenwise transformations, characterizing algorithms that transformers can represent simply.
Python definitions of its core operations are provided in \Cref{lst:primitives} in the appendix.
We now prove that:
\begin{proposition}\label{prop:rasp}
    The minimal model of rewriting admits a short RASP-L program (\Cref{lst:rewrite}) shared across all source documents and instruction sequences.
\end{proposition}
A proof can be found in \Cref{sec:rasp_proof}.
We now connect our minimal model of rewriting to a specific version of the MDL principle (\Cref{sec:preliminaries}) that predicts which functions transformers learn:

\begin{lavenderbox}
\textbf{RASP MDL principle}~\citep[excerpt]{zhou2024algorithms}\textbf{.}
\emph{For symbolic tasks, transformers tend to learn the shortest RASP-L program which fits the training set.}
\end{lavenderbox}

Based on \Cref{prop:rasp}, this suggests that under sufficiently diverse training examples that rule out simpler RASP-L programs that fit the training set, transformers would learn the minimal rewriting model applicable across documents with different contents and rewriting instructions.
The required diversity may arise naturally from the structure of natural language, in which shared transformations can be applied across various contents and linguistic forms~\citep{harris1968mathematical,bottou2025fiction}.
Such a program applies the same underlying operations to different source documents, selecting and restructuring information according to the rewriting instructions.
Our abstraction thus provides a computational rationale for why these rewriting operations may be accessible to relatively small language models.
Once the relevant linguistic capabilities are available, reusing and restructuring source information can require only modest additional computational machinery.
Further empirical evidence of our minimal rewriting model can be found in \Cref{app:recall}. 

\section{Learning from rewritten data}
\label{sec:learning-from-rewritten-data}

Having established that many rewritings can be simple for a language model to learn and apply, we now turn to the second part of our hypothesis, that these rewritings can induce novel generalizable representations in the learner language model.
We formalize this argument through computationally bounded information, quantified as epiplexity \Cref{eq:heuristic}.
The key idea is the following:

\fbox{\parbox{\dimexpr\textwidth-2\fboxsep-2\fboxrule\relax}{%
\emph{Rewriting changes the learner's prediction problem, requiring it to capture different structure and thereby learn novel representations.}
}}

Under our minimal model of rewriting (\Cref{sec:learning-to-rewrite}), we construct three rewritings that can provably increase epiplexity.
This includes removing information from a source document, reordering the same information for a causal model class, and altering the factual content.
{\color{black}
First two are loosely analogous to summarization and to fact-preserving rewrites such as Wikipedia-style and QA rewriting (\Cref{sec:learning-to-rewrite}), which are commonly used in practice.
The third however, has no clear counterpart since non-factual rewriting is rarely used. We therefore examine the effect of fictional rewriting empirically in \Cref{sec:exp-fictional}.
}

\paragraph{Setup.}
We consider polynomial-time computable functions $f:Z\times A\to B$ over finite sets such that, for each seed $z\in Z$, the map $f_z:A\to B$ can not be distinguished from a random function in polynomial time without knowing $z$, as in an encryption scheme with secret key $z$.
For example, $A$ and $B$ may be names and ages, and $z$ a hidden rule assigning facts such as $f_z(\texttt{Alice})=\texttt{30}$.
With a fixed seed $z$, we consider source documents ${\bf x}_{z}$ defined as a random variable:
\begin{equation}
    {\bf x}_{z} \coloneqq (\phi_\mathsf{seed}, z, \phi_\mathsf{in}, a, \phi_\mathsf{out}, f_z(a)),\qquad a\sim \mathsf{U}(A).
\end{equation}
We make this construction precise in \Cref{app:prf} using pseudorandom functions (PRFs).

\paragraph{Deletion.}
We first consider the following rewriting instruction which deletes $z$:
\begin{equation}\label{eq:delete}
    I_\mathsf{del}=(\phi_\mathsf{in}, s, \phi_\mathsf{out}, s)\qquad \Longrightarrow \qquad \mathsf{rewrite}({\bf x}_{z}, I_\mathsf{del}) = (t_{\mathsf{in}, s}, a, t_{\mathsf{out}, s}, f_z(a)),
\end{equation}
where $s$ is a fixed style.
{\color{black}Since $I_\mathsf{del}$ does not request $\phi_\mathsf{seed}$, the seed $z$ does not appear in the rewritten document, although the document still depends on $z$ through $f_z(a)$.}
To compute epiplexity in this setting based on \Cref{eq:mdl} and \Cref{eq:heuristic}, we must choose a computationally bounded model class $\mathcal{P}=\{p\}$ and a coding scheme for the model that defines $|p|$.
We take $\mathcal{P}$ as all computable probabilistic models that support sampling and likelihood evaluation within a polynomial-time budget, and use a prefix-free coding scheme independent of $m$, where $2^m \coloneqq |A|$. Then,
\begin{equation}\label{eq:rv_epiplexity}
    p^\star_{{\bf x}_{z}} = \argmin_{p\in \mathcal{P}}\left\{|p| + \mathbb{E}[-\log p({\bf x}_{z}\mid m)]\right\}
\end{equation}
becomes the model minimizing two-part MDL.
{\color{black}$m$ is provided as public auxiliary information.}
For brevity, let epiplexity of ${\bf x}_{z}$ be $S({\bf x}_{z})=|p^\star_{{\bf x}_{z}}|$~\citep{finzi2026entropy}.
We prove,
\begin{proposition}
\label{prop:deletion}
    Under the above setup, there exists a constant $C$, independent of $m$, such that for every sufficiently large $m$, some seed $z$ satisfies
    \begin{equation}
        S({\bf x}_{z}) < C < \lfloor \log m\rfloor < S(\mathsf{rewrite}({\bf x}_{z}, I_\mathsf{del})).
    \end{equation}
    Therefore, for this seed $z$, the rewriting \Cref{eq:delete} increases epiplexity by more than $\lfloor \log m\rfloor - C$, a gap that grows without bound.
\end{proposition}
A proof can be found in \Cref{app:deletion}.
Intuitively, an observed seed $z$ lets the model predict $f_z(a)$ without learning seed-specific structure. After deleting $z$, encoding the shared seed-dependent rule becomes more efficient than describing outputs individually as $m$ grows. MDL thus favors encoding seed-specific information in the model, increasing epiplexity through its codelength.


\paragraph{Reordering.}
We now prove that, within a causal model class akin to transformer language models, even invertible rewritings that preserve all information of the source can increase epiplexity.
The key idea is to employ a reordering to move the seed $z$ to after the output $f_z(a)$, making it unavailable in the observed prefix when $f_z(a)$ is predicted.
\begin{equation}\label{eq:reorder}
    I_\mathsf{ord} = (\phi_\mathsf{in}, s, \phi_\mathsf{out}, s, \phi_\mathsf{seed}, s)\quad \Longrightarrow \quad \mathsf{rewrite}({\bf x}_{z}, I_\mathsf{ord}) = (t_{\mathsf{in}, s}, a, t_{\mathsf{out}, s}, f_z(a), t_{\mathsf{seed}, s}, z),
\end{equation}
where $s$ is a fixed style.
To compute epiplexity, we consider a model class $\mathcal{P}$ composed of all computable autoregressive probabilistic models expressed as $p({\bf x}\mid m) = \prod_{i=1}^{n}p(x_i\mid x_{<i},m)$, where ${\bf x} = (x_1, x_2, \ldots, x_n)$, that support sampling and likelihood evaluation within a polynomial-time budget, and prove the following:
\begin{proposition}
\label{prop:reordering}
Under the above setup, there exists a constant $C$, independent of $m$, such that for every sufficiently large $m$, some seed $z$ satisfies
\begin{equation}
    S({\bf x}_{z}) < C < \lfloor \log m\rfloor < S(\mathsf{rewrite}({\bf x}_{z}, I_\mathsf{ord})).
\end{equation}
Hence a fixed invertible rewriting can increase causal epiplexity by an unbounded amount.
\end{proposition}
A proof can be found in \Cref{app:reordering}. When the seed $z$ precedes $f_z(a)$, the model can predict it without encoding the seed. Reordering makes $z$ inaccessible during causal prediction, favoring its encoding in the model and increasing epiplexity, as with deletion.

\paragraph{Fictional rewriting.}
While the aforementioned rewrites are close to ones used in practice, we now show that a less conventional choice of non-factual rewritings that alter the underlying facts of the source document can also increase epiplexity.

Let us define a \emph{fictional rewriting} as a rewriting that keeps the seed $z$ disclosed and the rule $f_z$ fixed, but depicts a new, ``imagined'' input $a' \neq a$ in place of the existing input $a$, together with the updated output $f_z(a')$. To choose the imagined input, we use a polynomial-time computable function $\pi:W\times A\to A$ over finite sets, such that for each seed $w\in W$ the map $\pi_w:A\to A$ is a permutation of $A$. In analogy with $f$, we assume that $\pi_w$ cannot be distinguished from a random permutation in polynomial time if $w$ is not known. We additionally assume that $w$ is fixed across the data distribution and $|W|\le 2^{m/3}$, so that $w$ is shorter than an input. This seed is different from $z$, and is never written in the document. With these, the new input is $a'=\pi_w(a)$ and its output is $f_z(\pi_w(a))$, computed under the disclosed seed.

We compare two ways of extending the source ${\bf x}_{z}$ using additional pair of template and value: fictional and factual. The fictional instruction add a template $t_{\mathsf{out},\mathsf{fic}}$ and apply it to $f_z(\pi_w(a))$:
\begin{equation}\label{eq:fictional}
\begin{aligned}
    I_\mathsf{fic}&=(\phi_\mathsf{seed}, s, \phi_\mathsf{in}, s, \phi_\mathsf{out}, s, \phi_\mathsf{in}, s_\mathsf{fic}, \phi_\mathsf{out}, s_\mathsf{fic})
    \\
    \Longrightarrow\quad\mathsf{rewrite}({\bf x}_{z}, I_\mathsf{fic}) &=(t_{\mathsf{seed},s}, z, t_{\mathsf{in},s}, a, t_{\mathsf{out},s}, f_z(a), t_{\mathsf{in},\mathsf{fic}}, \pi_w(a), t_{\mathsf{out},\mathsf{fic}}, f_z(\pi_w(a))).
\end{aligned}
\end{equation}
The factual instruction add a template $t_{\mathsf{out},s'}$ and apply it to $f_z(a)$, while leaving $a$ unpermuted.
\begin{equation}\label{eq:factual}
\begin{aligned}
    I_\mathsf{fact}&=(\phi_\mathsf{seed}, s, \phi_\mathsf{in}, s, \phi_\mathsf{out}, s, \phi_\mathsf{in}, s',\; \phi_\mathsf{out}, s')
    \\
    \Longrightarrow\quad\mathsf{rewrite}({\bf x}_{z}, I_\mathsf{fact}) &=(t_{\mathsf{seed},s}, z, t_{\mathsf{in},s}, a, t_{\mathsf{out},s}, f_z(a), t_{\mathsf{in},s'}, a,\; t_{\mathsf{out},s'}, f_z(a)).
\end{aligned}
\end{equation}

\begin{proposition}
\label{prop:fiction}
    Under the above setup, there exists a constant $C$, independent of $m$,
    such that for every sufficiently large $m$, some pair of seeds $(z,w)$
    satisfies
    \begin{equation}\label{eq:fiction-main}
        \max\bigl\{S({\bf x}_{z}),\;S(\mathsf{rewrite}({\bf x}_{z}, I_\mathsf{fact}))\bigr\}
        < C < \lfloor\log m\rfloor < S(\mathsf{rewrite}({\bf x}_{z}, I_\mathsf{fic}))
    \end{equation}
    Thus a fictional rewriting can increase epiplexity more than a factual rewriting.
\end{proposition}

A proof can be found in \Cref{app:fiction}. Intuitively, the factual extension adds no unexplained structure because $a$ and $f_z(a)$ are already determined by the known $z$ and $a$. In contrast, the fictional extension introduces $\pi_w(a)$, whose shared regularity depends on an undisclosed seed $w$. As the dataset grows, encoding $w$ becomes cheaper than describing the transformed input individually, so minimizing description length favors learning this rule and increases epiplexity.

{\color{black}
Every model we constructed in the propositions belongs to their respective model class $\mathcal{P}$ since the time budget constrains sampling and likelihood evaluation, not its optimization process.
Our results thus concern which model is optimal, regardless of how it is obtained.
In some cases, it is easy to see how the optimal model could be found: in Proposition~\ref{prop:reordering}, gradient descent can be applied to find the optimal model~\citep{carlini2019secret} since there exists a seed at the end of the document so that the model does not have to invert a PRF.
The PRF assumptions of $f$ constructed in setup is therefore used only for the lower bound, not to restrict the model class. It shows that a short model which cannot store $z$, cannot predict $f_z(a)$ better than it would predict a random function.
}

Together, these constructions show that rewriting can substantially change the structure available to a learner. Removing information or changing its order can make the rewritten data require more structure to predict, even when no new information is added. The fictional construction shows that this effect does not require preserving the factual content of the source. Thus, rewriting does not need to add new knowledge or perform only a fact-preserving transformation to
{\color{black}induce additional structure.
In the next section, we examine empirically whether rewriting has comparable effects in practical settings, and whether they are accompanied by improved generalization.}


\section{Experiments}
\label{sec:experiments}

Through our experiments, we aim to answer the following key questions:
\begin{enumerate}[label={\bf Q\arabic*}.,leftmargin=*]
    \item Can a language model trained on natural language perform rewritings on unseen inputs, although it cannot solve the downstream task those rewritings improve? (\Cref{subsec:rewrite-tasks})
    \item When pretraining on rewritten data improves generalization, does this coincide with an increase in structural information compressed in the learner? (\Cref{subsec:exp-generalization})
    \item Can fictional rewritings that do not preserve factuality improve generalization on a downstream task by increasing structural information? (\Cref{sec:exp-fictional})
\end{enumerate}

{\color{black}
\textbf{Setup.}
Following prior work on generalization and memorization in language models (\Cref{sec:related_work}), we employ controlled knowledge corpora. We split the basic facts $D$ into ``in-distribution'' (ID) and ``out-of-distribution'' (OOD) sets $D_\mathsf{ID}$ and $D_\mathsf{OOD}$, and apply task-specific deduction rules within each split to construct the respective inferred facts $F_\mathsf{ID}$ and $F_\mathsf{OOD}$. Each model is pretrained, fine-tuned on $F_\mathsf{ID}$ in question-answer form, and evaluated on $F_\mathsf{OOD}$ to test rule generalization. The two conditions differ only in the pretraining set. The original $D_0$ contains every basic fact in $D$ and the ID inferred facts in statement form. The rewritten set $D' = D_0 \cup R$ adds the rewrites $R$ produced by the rewriting model. We consider problems with known useful rewrites. Examples are in \Cref{app:data-example}.
}


\begin{itemize}[leftmargin=*]
\item \emph{Knowledge extraction.} This task asks whether a learner can answer questions about people after pretraining on their biographies.
Following \citet{allen2023physics}, $D$ has synthetic biographies of 200,000 distinct people, split equally into ID and OOD. Each biography has six sentences stating their birth date, birth city, university, major, employer, and work city, in that order.
For the downstream task, each inferred fact gives a person and asks for an attribute.
It is known that models pretrained on $D$ fail to associate each person with all attributes, leading to poor generalization.
We set $D_0$ to $D$.
{\color{black}
A known useful rewriting adds paraphrases of each ID biography~\citep{allen2023physics}.
}

\item \emph{Knowledge reversal.}
Also called inverse search, this task asks whether a learner can make deductions of the form ``B is A'' after pretraining on ``A is B''.
Following \citet{ma2026breaking}, we build $D$ as a dataset of 1,000 facts ``$h$ has a husband named $t$'', each with a unique head $h$ and tail $t$, split into 80\% $D_\mathsf{ID}$ and 20\% $D_\mathsf{OOD}$.
For the downstream task, each inferred fact provides a tail $t$ and asks for the related head $h$.
Language models are known to struggle to generalize, a phenomenon known as the reversal curse~\citep{berglund2023reversal}.
We set $D_0$ to $D$ together with the reverse statements of the ID facts.
{\color{black}
A known helpful rewriting adds an identity fact ``$e$ is $e$'' for every head and tail entity, called the identity bridge~\citep{ma2026breaking}.
}

\item \emph{Knowledge composition.}
This task tests whether a learner can perform two-hop deductions such as ``A's dad's age is C'' after pretraining on ``A's dad is B'' and ``B's age is C''.
Following \citet{lin2026unveiling}, $D$ contains $(h, r_1, b)$ or $(b, r_2, t)$, where $h, b, t$ are head, bridge, and tail entities from disjoint sets $H, B, T$ each of size 500, and $r_1$ and $r_2$ are relations from disjoint sets $R_1,R_2$ each of size five.
We split each hop's facts 80\% ID and 20\% OOD.
For the downstream task, each inferred fact in $F_\mathsf{ID}$ provides $(h, r_1, r_2)$ and asks for $t$, based on $(h,r_1,b), (b, r_2, t)\in D_\mathsf{ID}$, with the same applying to $F_\mathsf{OOD}$.
This task requires challenging compositional generalization~\citep{wang2024grokked}.
We set $D_0$ to $D$ together with the two-hop statements composed from ID facts.
{\color{black}
A known helpful rewriting adds an identity fact $(b, r_\mathrm{id}, b)$ for each bridge $b \in B$, and the identity two-hop statements $(h, r_1, r_\mathrm{id}, b)$ and $(b, r_\mathrm{id}, r_2, t)$ for each ID basic fact.
}
\end{itemize}

Throughout our experiments, we use standard decoder-only transformer models with 1.1B parameters, leveraging TinyLlama~\citep{zhang2024tinyllama} architecture and, optionally, trained weights.
For the rewriting model, we use TinyLlama-1.1B-Chat which is pretrained on raw human text and then tuned for chat, as our rewrites are specified by an instruction.
The learner model is pretrained from scratch followed by fine-tuning, allowing us to isolate the effect of data rewriting during pretraining.
Further experimental details are provided in \Cref{app:exp-details}.

\begin{table}[t]
\centering
\vspace{-0.5em}
\caption{Rewriting accuracy (\%) of the rewriting model on unseen basic facts in $D$ versus its own test accuracy (\%) on $F_\mathsf{OOD}$ after continued pretraining on $D$ and fine-tuning on $F_\mathsf{ID}$.
}
\vspace{-1em}
\footnotesize
\setlength{\tabcolsep}{4pt}
\begin{tabularx}{\linewidth}{@{}l >{\raggedright\arraybackslash}X c c@{}}
\toprule
\textbf{Task} & \textbf{Rewriting} & \textbf{RW Acc.} & \textbf{Task Acc.} \\
\midrule
\multirow{3}{*}{Extraction} & $\bullet$ \textit{Olivia Mckenzie Johns arrived on December 3, 1834. He feels a deep connection to \ldots} $\to$ \textit{Olivia Mckenzie Johns was born on December 3, 1834, in Baton Rouge, Louisiana, \ldots} & \multirow{3}{*}{91.6} & \multirow{3}{*}{6.3} \\  
\midrule
\multirow{2}{*}{Reversal} & $\bullet$ \textit{Sinclair has a husband named Paul.} $(h, r, t)$ & \multirow{2}{*}{100.0} & \multirow{2}{*}{0.0} \\  
\quad & $\to$ \textit{Paul has a self named Paul.} $(t, r_\mathrm{id}, t)$ & & \\
\midrule
\multirow{5}{*}{Composition} & $\bullet$ \textit{Caldman} $(b)$ $\to$ \textit{Caldman has a self named Caldman.} $(b, r_\mathrm{id}, b)$ & \multirow{5}{*}{100.0} & \multirow{5}{*}{0.7} \\ 
& $\bullet$ \textit{Mereden has a spouse named Anthony.} $(h, r_1, b)$ & & \\ 
& $\to$ \textit{Mereden has a spouse whose self is named Anthony.} $(h, r_1, r_\mathrm{id}, b)$ & & \\
& $\bullet$ \textit{Anthony has a boss named Pemwick.} $(b, r_2, t)$ & & \\
& $\to$ \textit{Anthony has a self whose boss is named Pemwick.} $(b, r_\mathrm{id}, r_2, t)$ & & \\ 
\bottomrule
\end{tabularx}
\label{tab:rewrite-acc}
\end{table}

\vspace{-0.5em}
\subsection{Language models can rewrite for tasks they cannot solve (Q1)}
\label{subsec:rewrite-tasks}
\vspace{-0.2em}

To answer \textbf{Q1}, we test whether TinyLlama-1.1B-Chat can successfully rewrite unseen facts in $D$ to help a downstream learner solve a task, and whether it itself generalizes to the task after continued pretraining on $D$ and fine-tuning on $F_\mathsf{ID}$.
To quantify the accuracy of rewriting, we measure exact-match accuracy for reversal and composition, where each rewrite has a unique correct output.
For extraction, since there is no unique paraphrasing, we score a rewritten biography as correct if it preserves all six attribute values. We use rejection sampling to suppress noisy rewrites (\Cref{app:rewriting-prompts}).

The results are in \Cref{tab:rewrite-acc}.
The rewriting model almost perfectly produces identity rewrites for knowledge reversal and two-hop composition.
The few failures come from entity names that the model occasionally misspells, which is mitigated by using one more sample (\Cref{app:rewriting-prompts}).
Likewise, for extraction, the model performs a correct rewrite for 91.6\% of all biographies.
Notably, by contrast, its own downstream test accuracy after continued training is near zero across all tasks.
The model thus successfully produces rewrites for a task without being able to solve that task itself, thereby answering \textbf{Q1} affirmatively.
Next subsection uses rewritten datasets built in this subsection.

\subsection{Rewriting improves downstream generalization and epiplexity (Q2)}
\label{subsec:exp-generalization}

\begin{table}[t]
\centering
\footnotesize
\caption{Downstream OOD accuracy and estimated epiplexity across three randomized experiments.}
\begin{tabular}{@{}lcccc@{}}
\toprule
\multirow{2}{*}{\textbf{Task}} & \multirow{2}{*}{\textbf{Rewriting}} & \multicolumn{2}{c}{\textbf{OOD Accuracy} (\%)} & \textbf{Epiplexity} \\
& & first-token & exact & (Mbit) \\
\midrule
\multirow{2}{*}{Extraction}
& $\times$ & 19.7 $\pm$ 1.4 & 4.5 $\pm$ 0.7 & -279.836 $\pm$ 5.618 \\
& $\ocircle$ & \textbf{34.5 $\pm$ 1.3} & \textbf{27.5 $\pm$ 2.9} & \textbf{21.997 $\pm$ 0.472} \\
\midrule
\multirow{2}{*}{Reversal}
& $\times$ & 0.5 $\pm$ 0.0 & 0.0 $\pm$ 0.0 & -0.122 $\pm$ 0.006 \\
& $\ocircle$ & \textbf{37.3 $\pm$ 3.3} & \textbf{26.7 $\pm$ 2.5} & \textbf{0.106 $\pm$ 0.002} \\
\midrule
\multirow{2}{*}{Composition}
& $\times$ & 56.7 $\pm$ 1.8 & 48.6 $\pm$ 3.6 & 0.016 $\pm$ 0.029 \\
& $\ocircle$ & \textbf{70.2 $\pm$ 1.2} & \textbf{63.2 $\pm$ 4.2} & \textbf{0.269 $\pm$ 0.006} \\
\bottomrule
\end{tabular}
\label{tab:main}
\end{table}

To answer \textbf{Q2}, we pretrain randomly initialized TinyLlama-1.1B models on original ($D_0$) or rewritten ($D'$) basic facts, supplemented with identical deductions from $D_{\mathsf{ID}}$.
We then fine-tune them on ID inferred facts $F_\mathsf{ID}$, and evaluate them on OOD inferred facts $F_\mathsf{OOD}$.
To test whether the resulting improvement in generalization coincides with an increase in the structural information compressed in the learner, we estimate and compare epiplexity \Cref{eq:epiplexity} between the original and rewritten pretraining data, using blockwise prequential estimation~\citep{perez2021rissanen} which fits our token-matched multi-epoch setting.
Details are provided in \Cref{app:block-epi}.

The results are in \Cref{tab:main}, showing that rewriting pretraining data consistently improves downstream OOD generalization.
This is consistent with, and extends, prior findings on those knowledge tasks~\citep{allen2023physics,ma2026breaking,lin2026unveiling}.
A token-matched repetition ablation shows that this gain is not explained by additional exposure to ID facts alone (\Cref{app:ablation-repeat}).
Furthermore, the estimated epiplexity increases in all tested cases, supporting that improved generalization through simple rewritings coincide with an increase in structural regularities, thereby providing an affirmative answer to \textbf{Q2}.

\subsection{Fictional rewriting can improve generalization and epiplexity (Q3)}
\label{sec:exp-fictional}

\begin{table}[t]
\centering
\caption{Rewriting accuracy (\%) of the rewriting model on unseen facts in $D$ versus its own test accuracy (\%) on $F_\mathsf{OOD}$ after continued pretraining on $D$ and fine-tuning on $F_\mathsf{ID}$ of composition task.
}
\footnotesize
\setlength{\tabcolsep}{4pt}
\begin{tabularx}{\linewidth}{@{}>{\raggedright\arraybackslash}X @{\hspace{6pt}}c@{\hspace{6pt}}c@{}}
\toprule
\multirow{2}{*}{\textbf{Rewriting}} & \textbf{RW} & \textbf{Task} \\
 & \textbf{Acc.} & \textbf{Acc.} \\
\midrule
\textit{Anthony has a boss named Pemwick.} $(b, r_2, t)$ & & \multirow{9}{*}{0.7} \\
$\to$ \textit{Anthony has a giver named Larkbury.} $(b,r_\pi,\pi(b))$ & 100 & \\
$\to$ \textit{Larkbury has a receiver named Anthony.} $(\pi(b),r_\pi^{-1},b)$ & 100 & \\
$\to$ \textit{Anthony has a giver whose receiver is named Anthony.} $(b,r_\pi,r_\pi^{-1},b)$ & 100 & \\
$\to$ \textit{Larkbury has a receiver whose giver is named Larkbury.} $(\pi(b),r_\pi^{-1},r_\pi,\pi(b))$ & 100 & \\
$\to$ \textit{Mereden has a spouse whose giver is named Larkbury.} $(h,r_1,r_\pi,\pi(b))$ & 100 & \\
$\to$ \textit{Larkbury has a receiver whose boss is named Pemwick.} $(\pi(b),r_\pi^{-1},r_2,t)$ & 100 & \\
$\to$ \textit{\color{black}Marlridge has a spouse whose giver's receiver is named Lockborne.} $(h, r_1, r_\pi, r_\pi^{-1},b)$ & 100 & \\
$\to$ \textit{\color{black}Fernhouse has a giver whose receiver's friend is named Beckmont.} $(b, r_\pi, r_\pi^{-1},r_2,t)$ & 100 & \\
\bottomrule
\end{tabularx}
\label{tab:rewrite-acc-fiction}
\end{table}

\begin{table}[t]
\centering
\footnotesize
\caption{Downstream OOD accuracy and estimated epiplexity across three randomized experiments.}
\begin{tabular}{@{}llccc@{}}
\toprule
\multirow{2}{*}{\textbf{Task}} & \multirow{2}{*}{\textbf{Rewriting}} & \multicolumn{2}{c}{\textbf{OOD Accuracy} (\%)} & \textbf{Epiplexity} \\
& & first-token & exact & (Mbit) \\
\midrule
\multirow{3}{*}{Composition}
& $\times$ & 56.7 $\pm$ 1.8 & 48.6 $\pm$ 3.6 & 0.016 $\pm$ 0.029 \\
& Identity & 70.2 $\pm$ 1.2 & 63.2 $\pm$ 4.2 & 0.269 $\pm$ 0.006 \\
& Fictional (Bichsel's Revenge) & \textbf{80.8 $\pm$ 2.0} & \textbf{75.1 $\pm$ 1.8} & \textbf{0.374 $\pm$ 0.011} \\
\bottomrule
\end{tabular}
\label{tab:fiction}
\end{table}

While all rewritings in the previous experiments preserve facts, as per \Cref{sec:learning-from-rewritten-data}, our explanation predicts that a rewriting need not be factual to improve downstream generalization.
It only needs to create new structural information across pretraining data which is useful for downstream generalization.
To validate this hypothesis (\textbf{Q3}), we test a novel non-factual, or fictional, rewriting.

To this end, we take the basic facts in $D$ to define the world.
A rewrite is factual if every statement it produces is entailed by the facts under this world.
Rephrasing and identity rewrites are factual in this sense.
A rewrite is fictional if it introduces a relation absent from the world and use them arbitrarily, so that its statements are not entailed by the basic facts (\Cref{prop:fiction}).
Since downstream tasks ask about the world, any gain from fictional data cannot come from the facts it conveys.

On the knowledge composition task, we propose a fictional rewrite which we call \emph{Bichsel's Revenge}.
It is inspired by ``A Table Is a Table'', a short story by the writer Peter Bichsel~\citep{bichsel1969kindergeschichten}.
In the story, a lonely old man is bored with a life where nothing ever changes. He decides to shake things up by renaming everything around him: his bed becomes a ``picture'', the table becomes a ``carpet'', the chair an ``alarm clock'', and so on.
He practices his new vocabulary until he forgets the original words.
In the end he can no longer understand other people, they can't understand him, and he stops speaking altogether, left completely isolated.
While this tragedy is often used to illustrate how private language loses communication with language as a social object~\citep{wittgenstein1968philosophical}, we take an opposite view and use renaming to create a rewriting that increases structural information.

We define Bichsel's Revenge as follows.
Let $\pi: B \to B$ be a fixed renaming of the bridge entities $B$. We introduce two new relations, $r_\pi$ and $r_\pi^{-1}$, defined by $r_\pi: b \mapsto \pi(b)$ and $r_\pi^{-1}: \pi(b) \mapsto b$.
The rewritten data then contain, for every $b \in B$, basic facts $(b, r_\pi, \pi(b))$ and $(\pi(b), r_\pi^{-1}, b)$, the round-trip facts $(b, r_\pi, r_\pi^{-1}, b)$ and $(\pi(b), r_\pi^{-1}, r_\pi, \pi(b))$, the two-hop facts $(h, r_1, r_\pi, \pi(b))$ and $(\pi(b), r_\pi^{-1}, r_2, t)$,
{\color{black}together with the round two-hop facts $(h, r_1, r_\pi, r_\pi^{-1}, b)$ and $(b, r_\pi, r_\pi^{-1}, r_2, t)$}
for every ID basic fact $(h, r_1, b)$ and $(b, r_2, t)$.
As such, this rewriting introduces relations implied by an arbitrary choice of renaming nonexistent in the world.

We test this rewriting in \Cref{tab:rewrite-acc-fiction,tab:fiction}.
Given $\pi$, the rewriting model almost perfectly rewrites unseen inputs, indicating simplicity (also see \Cref{app:data-example}).
Yet, we find that it substantially improves
\begin{wrapfigure}[15]{r}{0.35\textwidth}
  \vspace{-0.6em}
  \centering
  \includegraphics[width=\linewidth]{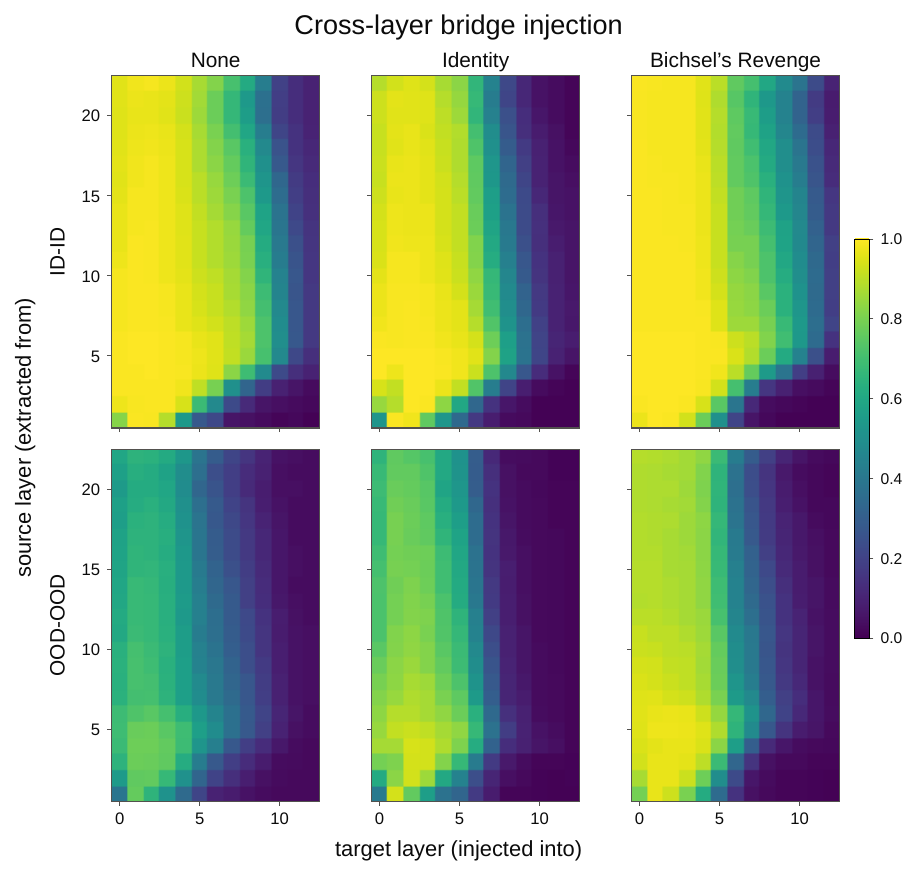}
  \vspace{-1em}
  \caption{A visualization of cross-layer transfer of first-hop states.}
  \label{fig:probing}
\end{wrapfigure}
compositional generalization compared to the identity bridge rewriting proposed in prior work~\citep{lin2026unveiling}, with a larger epiplexity increase suggesting more learned structure.
Notably, since $\pi=\mathrm{id}$ does not perform better than random permutation, we can see that the use of nontrivial renaming is important (\Cref{app:ablation-permutation}).

Following \citet{lin2026unveiling}, we test whether fictional rewriting makes first-hop states more useful for second-hop prediction as identity rewriting does (details in \Cref{app:probing}).
We extract the bridge hidden state from one task query (source) and use it to replace the corresponding state in another query (target) with the same relations but a different head. \Cref{fig:probing} shows the fraction of pairs where the patched model prefers the source query's answer over the target's. This preference in OOD compositions increases under fictional rewrites, indicating more generalizable representation (usable first-hop states).

\section{Conclusion}
We propose the rewriting-pretraining gap as a complementary account of how one model can improve another's generalization by rewriting pretraining data without possessing the target capabilities itself. Simple rewritings have short description lengths and are learnable from diverse natural language, whereas predicting their outputs requires the learner to capture additional structure. We prove this for specific constructions, and observe in controlled knowledge tasks that an increase in estimated epiplexity accompanies improved generalization, even when the rewriting does not preserve factuality. Our propositions establish that such an increase is possible rather than describe rewritings used in practice, and the link between the acquired structure and downstream generalization remains empirical. Whether these effects extend to large-scale pretraining is left for future work. Nevertheless, our findings suggest designing synthetic data for the structure they induce in learners, instead of solely for the content they preserve.

\section*{Acknowledgment}
This work is supported in part by the National Research Foundation of Korea (RS-2024-00351212) and the Institute of Information \& Communications Technology Planning \& Evaluation (IITP) (RS-2024-00509279, RS-2026-25518317, and RS-2019-II190075), funded by the Korean Government (MSIT).
We would like to thank Jatin Prakash and Aditi Raghunathan for valuable discussions.







\bibliography{iclr2027_conference}
\bibliographystyle{iclr2027_conference}

\newpage
\appendix

\section{Existing LLM generation prompts}
\label{app:existing-prompt}

In \Cref{sec:learning-to-rewrite}, we focus our analysis to rewriting operations on pretraining data where relatively smaller rewriting models empirically perform competitively to larger ones in terms of improving downstream task performance, which constitute some of the most counterintuitive observations on rewriting (\Cref{sec:introduction}).
Across the literature~\citep{maini2024rephrasing,nguyen2025recycling,su2025nemotron,kang2025demystifying,maini2025beyondweb,niklaus2026can}, we identify the following such cases: Wikipedia-style rewriting~\citep{maini2024rephrasing,kang2025demystifying}, QA rewriting~\citep{kang2025demystifying,niklaus2026can}, and summarization~\citep{niklaus2026can}, shown in \Cref{tab:prompts}.
\begin{itemize}[leftmargin=*]
\item \citet{maini2024rephrasing} have shown that Wikipedia-style rewriting using Qwen 1.8B and Mistral 7B achieves lower downstream perplexity on the Pile corpus than rewriting using Vicuna 13B.
\nocite{bai2023qwen,jiang2023mistral7b,gao2020pile,vicuna2023}
\item \citet{kang2025demystifying} have shown that Wikipedia-style and QA rewriting using Llama 3 8B achieve lower and similar downstream perplexity on the Pile, respectively, compared to Llama 3 70B.
\nocite{grattafiori2024llama}
\item \citet{niklaus2026can} have shown that summarization and QA rewriting using Gemma 3 1B achieve better downstream task performance across 12 benchmarks than rewriting using Gemma 3 12B.
\nocite{team2025gemma}
\end{itemize}

We list the full rewriting prompts used by the prior work cited in \Cref{sec:learning-to-rewrite}, quoted from the original papers. Each asks a language model to restate the input in a prescribed form while preserving its content, which is the setting our analysis models as simple rewriting.

\subsection{Prompts from \texorpdfstring{\citet{maini2024rephrasing}}{Maini et al. (2024)}}

\begin{promptbox}{Wikipedia style}
A chat between a curious user and an artificial intelligence assistant. The assistant gives helpful, detailed, and polite answers to the questions. [USER]: For the following paragraph give me a diverse paraphrase of the same in high quality English language as in sentences on Wikipedia: [TEXT]
\end{promptbox}

\subsection{Prompts from \texorpdfstring{\citet{kang2025demystifying}}{Kang et al. (2025)}}

\begin{promptbox}{Wikipedia style}
System Prompt: Provide direct and detailed response to the instructions without adding additional notes.
[USER]: For the following document, regardless of its original content or formatting, write a full article of the same content in high quality English language as in texts on Wikipedia: [TEXT]. Provide the rephrased article without any additional notes. Long article with full length and complete details. Rephrased article:
\end{promptbox}

\begin{promptbox}{QA style}
System Prompt: Provide direct and detailed response to the instructions without adding additional notes.
[USER]: For the following document, regardless of its original content or formatting, convert it into a comprehensive list of question-answer pairs with multiple tags of "Question:" followed by "Answer:", where questions and answers cover complete information of the original document. Document: [TEXT]. Provide the converted question-answer pairs without any additional notes. Question-answer pairs with corresponding tags ("Question:", "Answer:"):
\end{promptbox}

\subsection{Prompts from \texorpdfstring{\citet{niklaus2026can}}{Niklaus et al. (2026)}}

\begin{promptbox}{QA style}
Rewrite the document as a comprehensive FAQ (Frequently Asked Questions). Extract or infer the key questions a reader would have about this topic, then provide clear, direct answers. Order questions logically-from foundational to advanced, or by topic area. Each answer should be self-contained and understandable without reference to other answers. Ensure the FAQ works as a standalone document. Output only the FAQ, nothing else.
Document:
[TEXT]
\end{promptbox}

\begin{promptbox}{Summarization style}
Summarize the following text. Write a standalone summary without referencing the text. Directly start with the summary. Do not say anything else.
Document:
[TEXT]
\end{promptbox}

\section{RASP-L code}
\label{app:rasp}

Here, we provide a core and library RASP-L functions from \citet{zhou2024algorithms}. We also provide a short RASP-L program for our minimal rewriting model, using these functions.

\begin{listing}[H]
\noindent
\begin{minipage}[t]{0.44\linewidth}
\vspace{0pt}
\begin{lstlisting}[style=pydefault]
def tok_map(x, f):
    return np.array(
        [f(a) for a in x], dtype=int)

def seq_map(x, y, f):
    return np.array(
        [f(a, b) for a, b in zip(x, y)],
        dtype=int)

def indices(x):
    return np.arange(len(x))
\end{lstlisting}
\end{minipage}%
\hfill
\begin{minipage}[t]{0.52\linewidth}
\vspace{0pt}
\begin{lstlisting}[style=pydefault]
def kqv(k, q, v, pred, default=0):
    out = np.full(len(q), default, dtype=int)
    for i in range(len(q)):
        selected = [
            v[j] for j in range(i + 1)
            if pred(k[j], q[i])]
        if selected:
            out[i] = int(np.mean(selected))
    return out

def shift_right(x, n, default=0):
    return kqv(
        indices(x) + n, indices(x), x,
        lambda a, b: a == b,
        default=default)
\end{lstlisting}
\end{minipage}
\caption{Numpy implementation of RASP-L core and library functions.}
\label{lst:primitives}
\end{listing}

\begin{listing}[H]
\noindent
\begin{minipage}[t]{0.44\linewidth}
\vspace{0pt}
\begin{lstlisting}[style=pydefault]
# Fixed tokenwise functions.
def value_at(curr, prev):
    if curr == INS: return INS
    if curr == OUT: return EOS
    if curr in VALUES: return curr
    if prev in FIELDS and curr in STYLES:
        return TEMPLATE[prev, curr]
    return NULL

def query_at(curr, prev):
    if curr == OUT: return INS
    if curr in FIELD_OF: return FIELD_OF[curr]
    if curr in VALUES and prev in FIELD_OF: return prev
    return NOQUERY

def merge(a, b):
    return b if a == NULL else a
\end{lstlisting}
\end{minipage}%
\hfill
\begin{minipage}[t]{0.52\linewidth}
\vspace{0pt}
\begin{lstlisting}[style=pydefault]
# Straight-line RASP-L program.
def rewrite(x):
    prev = shift_right(x, 1, default=NULL)
    values = seq_map(x, prev, value_at)
    back1 = shift_right(values, 1, default=NULL)
    back2 = shift_right(values, 2, default=NULL)

    # Keys for source, instruction, and termination.
    source = seq_map(x, prev,
        lambda a, b: b if a in VALUES and b in FIELDS else NULL)
    plan = seq_map(x, back2,
        lambda a, b: b if a in STYLES else NULL)
    end = seq_map(x, back1,
        lambda a, b: b if a == OUT else NULL)

    # Combine the entries and perform lookup.
    keys = seq_map(source, plan, merge)
    keys = seq_map(keys, end, merge)
    queries = seq_map(x, prev, query_at)
    return kqv(keys, queries, values,
               lambda a, b: a == b, default=NULL)
\end{lstlisting}
\end{minipage}
\caption{A RASP-L program implementing the minimal rewriting model.}
\label{lst:rewrite}
\end{listing}

\section{Proofs}

\subsection{Proof of Proposition~\ref{prop:rasp}}
\label{sec:rasp_proof}

\begin{proof}
Let
\begin{gather}
{\bf c}=({\bf x},\langle\mathsf{ins}\rangle, \psi_1,s_1,\ldots,\psi_N,s_N, \langle\mathsf{out}\rangle)
\end{gather}
be the serialized prompt.
For each request $(\psi_j,s_j)$, write $T_j$ for its template token $t_{\psi_j,s_j}$. We extend this notation with the instruction-start and output-end symbols:
\begin{align}
T_j &= t_{\psi_j,s_j}\quad(1\le j\le N), \\
T_0 &= \langle\mathsf{ins}\rangle, \\
T_{N+1} &= \langle\mathsf{eos}\rangle.
\end{align}
Thus the source lookup and the transitions between successive requests can be written as
\begin{align}
\mathcal{L} = \{\phi_i\mapsto v_i:1\le i\le n\} \cup\{T_j\mapsto T_{j+1}:0\le j\le N\}.
\end{align}
The second set includes the transition to the first template and the transition from the last template to the end symbol. When $N=0$, it consists only of $\langle\mathsf{ins}\rangle\mapsto\langle\mathsf{eos}\rangle$.

Let $Y=\mathsf{rewrite}({\bf x},I)$ be the desired output. At each decoding step, the context consists of the serialized prompt ${\bf c}$ followed by the tokens generated so far. For the inductive correctness argument, let $y$ be a possibly empty prefix of $Y$, and write
\begin{gather}
\xi={\bf c}\mathbin{\Vert}y=(\xi_1,\ldots,\xi_L),
\end{gather}
where $\Vert$ denotes sequence concatenation.

Let $\mathtt{NULL}$ be a distinguished symbol that does not occur among the source, instruction, template, or delimiter tokens. For right shifts, nonexistent positions to the left of the sequence are padded with $\mathtt{NULL}$.

\Cref{lst:rewrite} first computes \texttt{prev} by shifting the context $\xi$ one position to the right, using $\mathtt{NULL}$ as padding. Thus \texttt{prev} contains the preceding token at each context position:
\begin{align}
\mathtt{prev}_\ell =
\begin{cases}
\mathtt{NULL}, & \ell=1, \\
\xi_{\ell-1}, & 2\le \ell\le L.
\end{cases}
\end{align}
The program then applies the fixed tokenwise function \texttt{value\_at} to each pair consisting of the current token and its predecessor:
\begin{align}
\alpha &= \mathsf{seq\_map}(\xi,\mathtt{prev},\mathsf{value\_at}),\\
\alpha_\ell &= \mathsf{value\_at}(\xi_\ell,\mathtt{prev}_\ell)\quad(1\le\ell\le L).
\end{align}
The resulting sequence $\alpha=(\alpha_1,\ldots,\alpha_L)$ is \texttt{values} in \Cref{lst:rewrite}. Each $\alpha_\ell$ stores the value returned when the final lookup selects position $\ell$. Expanding the definition of \texttt{value\_at} gives:
\begin{align}
\alpha_\ell=
\begin{cases}
\xi_\ell, & \xi_\ell\in \mathtt{VALUES}\cup\{\langle\mathsf{ins}\rangle\},\\
\langle\mathsf{eos}\rangle, & \xi_\ell=\langle\mathsf{out}\rangle,\\
t_{\xi_{\ell-1},\xi_\ell}, & \xi_{\ell-1}\in \mathtt{FIELDS},\ \xi_\ell\in \mathtt{STYLES},\\
\mathtt{NULL}, & \text{otherwise}.
\end{cases}
\end{align}
This is precisely \texttt{seq\_map(x, prev, value\_at)}, where \texttt{prev} is obtained by shifting $\xi$ right by one position. For subsequent right shifts of $\alpha$, we likewise use $\alpha_r=\mathtt{NULL}$ for $r\le 0$.

The sequence $\alpha$ determines what each position returns when selected.
We next construct the lookup-key sequence $\beta$, corresponding to \texttt{keys} in \Cref{lst:rewrite}. Each position $\ell$ then represents a lookup entry $\beta_\ell\mapsto \alpha_\ell$. Thus, to construct the desired relation $\mathcal{L}$, we assign to each stored value the key that should retrieve it.

The program first computes \texttt{back1} and \texttt{back2} by shifting $\alpha$ right by one and two positions, respectively. With $\mathtt{NULL}$ padding, their entries satisfy
\begin{align}
\mathtt{back1}_\ell &= \alpha_{\ell-1}, \nonumber\\
\mathtt{back2}_\ell &= \alpha_{\ell-2}.
\end{align}
Together with the preceding-token sequence $\mathtt{prev}$, these determine the lookup keys:
\begin{align}
\beta_\ell=
\begin{cases}
\mathtt{prev}_\ell,
  & \xi_\ell\in \mathtt{VALUES},\ \mathtt{prev}_\ell\in \mathtt{FIELDS},\\
\mathtt{back2}_\ell,
  & \xi_\ell\in \mathtt{STYLES},\\
\mathtt{back1}_\ell,
  & \xi_\ell=\langle\mathsf{out}\rangle,\\
\mathtt{NULL},
  & \text{otherwise}.
\end{cases}
\end{align}
The first three branches correspond to \texttt{source}, \texttt{plan}, and \texttt{end} in the listing. Their conditions are mutually exclusive, so the two applications of \texttt{merge} combine them into $\beta$.

At a source-value position, the current token is $v_i$ and its predecessor is $\phi_i$. Since $\alpha_\ell=v_i$, setting $\beta_\ell=\mathtt{prev}_\ell=\phi_i$ creates the entry $\phi_i\mapsto v_i$.

After emitting the value for a request, the program must determine which request comes next. We use the preceding output template to identify the completed request: distinct requested pairs have distinct template tokens. Accordingly, the lookup entry $T_{j-1}\mapsto T_j$ specifies the next template to emit after the value associated with $T_{j-1}$. These entries let the program follow the instruction order using the preceding template as its progress marker.

At the style position of request $j$, the auxiliary value is $\alpha_\ell=T_j$. To retrieve this template after completing the preceding request, its lookup key must be $T_{j-1}$. For $j=1$, the token two positions earlier is $\langle\mathsf{ins}\rangle$, whose auxiliary value is $T_0$. For $j>1$, the position two places earlier contains the preceding instruction's style $s_{j-1}$, whose auxiliary value is $T_{j-1}$. Hence, in both cases,
\begin{gather}
\beta_\ell=\alpha_{\ell-2}=T_{j-1},
\qquad
\alpha_\ell=T_j,
\end{gather}
which creates the entry $T_{j-1}\mapsto T_j$.

At the output delimiter, the auxiliary value is $\alpha_\ell=T_{N+1}=\langle\mathsf{eos}\rangle$. When $N>0$, the immediately preceding position contains the final instruction's style, whose auxiliary value is $T_N$. Thus $\beta_\ell=\alpha_{\ell-1}=T_N$ creates the termination entry $T_N\mapsto T_{N+1}$. When $N=0$, the preceding token is $\langle\mathsf{ins}\rangle$, so the same rule creates $T_0\mapsto T_1$, namely $\langle\mathsf{ins}\rangle\mapsto\langle\mathsf{eos}\rangle$.

All other lookup keys are $\mathtt{NULL}$. In particular, generated templates are neither styles nor delimiters, and generated values are preceded by templates rather than source fields. They therefore introduce no additional lookup entries. The pairs $(\beta_\ell,\alpha_\ell)$ with non-null keys are exactly the entries of $\mathcal{L}$.

Let $\mathcal{T}$ denote the template vocabulary. The fixed dictionary \texttt{FIELD\_OF} in \Cref{lst:rewrite} maps each template to the source field whose value it requires:
\begin{gather}
\mathtt{FIELD\_OF}[t_{\psi,s}]=\psi.
\end{gather}
Thus, after emitting a template, the program can identify the source value to retrieve. Next, the program constructs the query sequence $\gamma$, corresponding to \texttt{queries} in the listing, by applying \texttt{query\_at} to the current token and its predecessor:
\begin{align}
\gamma
&=\mathsf{seq\_map}
  (\xi,\mathtt{prev},\mathsf{query\_at}),\\
\gamma_\ell
&=
\begin{cases}
T_0,
  & \xi_\ell=\langle\mathsf{out}\rangle,\\
\mathtt{FIELD\_OF}[\xi_\ell],
  & \xi_\ell\in\mathcal{T},\\
\mathtt{prev}_\ell,
  & \xi_\ell\in \mathtt{VALUES},\
    \mathtt{prev}_\ell\in\mathcal{T},\\
\mathtt{NOQUERY},
  & \text{otherwise}.
\end{cases}
\end{align}

At $\langle\mathsf{out}\rangle$, no output has yet been generated. The query is therefore $T_0=\langle\mathsf{ins}\rangle$, which retrieves the first template through the entry $T_0\mapsto T_1$. And at a generated template $T_j=t_{\psi_j,s_j}$, \texttt{FIELD\_OF} returns $\psi_j$. The query therefore retrieves the required source value through the entry $\psi_j\mapsto v_{\psi_j}$. Lastly, at a generated value $v_{\psi_j}$, the preceding token is $T_j$. The query is therefore $T_j$, which retrieves $T_{j+1}$ through the instruction-transition entry $T_j\mapsto T_{j+1}$. This advances to the next requested template, or to the end symbol when $j=N$.

All other positions receive $\mathtt{NOQUERY}$, a reserved symbol distinct from $\mathtt{NULL}$ and every other lookup key. Consequently, these queries select no entries, including positions with null lookup keys.

Finally, the program evaluates
\begin{gather}
\zeta=\mathsf{kqv}
  (\beta,\gamma,\alpha,\mathsf{eq},
   \mathrm{default}=\mathtt{NULL}),
\end{gather}
where $\mathsf{eq}$ is the equality predicate $\mathsf{eq}(u,v)=(u=v)$. This is the final \texttt{kqv} call in the listing, with \texttt{keys}, \texttt{queries}, and \texttt{values} represented by $\beta$, $\gamma$, and $\alpha$, respectively.

At position $\ell$, this call selects the positions
\begin{equation}
\mathcal{M}_\ell = \{r:1\le r\le\ell,\ \beta_r=\gamma_\ell\}.
\end{equation}
It returns the mean of their auxiliary values, converted to an integer, or $\mathtt{NULL}$ if the selection is empty. The autoregressive decoder uses the final component $\zeta_L$ as the next-token prediction and appends it to the context.

For every required next-token query, the selection contains exactly one position. Indeed, the source fields $\phi_1,\ldots,\phi_n$ are unique. The transition keys $T_0,\ldots,T_N$ are also distinct, because the requested templates are distinct and $T_0$ is a reserved delimiter. Moreover, source fields, templates, and delimiters have disjoint vocabularies, and generated positions have null lookup keys. Thus no additional position matches a required query, and averaging returns its unique lookup value exactly.

All these entries lie in the prompt ${\bf c}$. Since output generation starts at its final delimiter, every required entry is available under the causal restriction $r\le\ell$. This restriction includes the current position, so an entry stored at $\langle\mathsf{out}\rangle$ is already available when generation begins.

The resulting next-token behavior is therefore
\begin{align}
\begin{array}{c|c|c}
\text{Context ending} & \gamma_L & \zeta_L\\
\hline
\langle\mathsf{out}\rangle
  & T_0 & T_1\\
T_j
  & \psi_j & v_{\psi_j}\\
(T_j,v_{\psi_j})
  & T_j & T_{j+1}
\end{array}
\end{align}
The last two rows apply for $1\le j\le N$. Starting from the empty generated prefix, the first row produces the first template. The remaining rows then alternate between retrieving a source value and advancing to the next template. By induction on the generated prefix, for $N\ge1$ the decoder produces
\begin{equation}
T_1,v_{\psi_1},\ldots,T_N,v_{\psi_N},T_{N+1},
\end{equation}
which is $\mathsf{rewrite}({\bf x},I)$ followed by $\langle\mathsf{eos}\rangle$. When $N=0$, the first row immediately returns $T_1=\langle\mathsf{eos}\rangle$. Repeated source values cause no ambiguity: after emitting a value, the program identifies the completed request by its preceding template.

\end{proof}

\subsection{Proof of Proposition~\ref{prop:deletion}}
\label{app:deletion}
\begin{proof}
We assume $|Z|=|A|=2^m$ and $|B|=2^{4m}$, and identify elements of each set with their binary indices. For $z\in Z$ and $a\in A$, write
\begin{equation*}
    {\bf x}_{z,a}\coloneqq(\phi_\mathsf{seed},z,\phi_\mathsf{in},a,\phi_\mathsf{out},f_z(a)),\qquad {\bf y}_{z,a}\coloneqq\mathsf{rewrite}({\bf x}_{z,a},I_\mathsf{del})=(t_{\mathsf{in},s},a,t_{\mathsf{out},s},f_z(a)),
\end{equation*}
and let ${\bf x}_z,{\bf y}_z$ denote the corresponding random documents with $a\sim\mathsf U(A)$. For $p\in \mathcal{P}$, let $L(p;{\bf x}_z\mid m)\coloneqq|p|+\mathbb E_a[-\log p({\bf x}_z\mid m)]$, so that $p^\star_{{\bf x}_z}$ minimizes $L(\,\cdot\,;{\bf x}_z\mid m)$.
We establish two bounds over a uniformly chosen seed $z\sim\mathsf U(Z)$ and then select a seed satisfying both.

\emph{Claim 1: at least $3/4$ of seeds induce bounded epiplexity.}

Let $p_{base}$ be a baseline model that samples $z'\sim\mathsf U(Z)$ and $a'\sim\mathsf U(A)$ independently and outputs ${\bf x}_{z',a'}$. Since the document contains its seed, we have $p_{base}({\bf x}_{z,a}\mid m)=2^{-2m}$. And since $p_{base}$ does not depend on the seed, its program length is a constant $|p_{base}|=c$, so $\min_{p\in \mathcal{P}}L(p;{\bf x}_z\mid m)\le 2m+c$.

For any admissible $p$, define $s_p(z)=\sum_{a\in A}p({\bf x}_{z,a}\mid m)$. The sets $\{{\bf x}_{z,a}:a\in A\}$ are disjoint for different seeds, so $\sum_{z\in Z}s_p(z)\le 1$. By Jensen's inequality,
\begin{equation}
    \label{eq:source-jensen}
    \mathbb E_a[-\log p({\bf x}_z\mid m)]\ge-\log\!\left(2^{-m}s_p(z)\right)=m-\log s_p(z).
\end{equation}
If $p$ beats or ties $p_{base}$, then $|p|+m-\log s_p(z)\le 2m+c$, i.e., $s_p(z)\ge 2^{|p|-m-c}$. Since $\sum_z s_p(z)\le 1$, at most $2^{m+c-|p|}$ seeds satisfy this, and since $|Z|=2^m$,
\begin{equation}
    \label{eq:source-key-bound}
    \Pr_z\!\left[L(p;{\bf x}_z\mid m)\le 2m+c\right]\le 2^{c-|p|}.
\end{equation}
Taking a union bound over all programs of length at least $C$, we have
\begin{equation}
\label{eq:first-bound}
    \Pr_z\!\left[\exists p:|p|\ge C,\ L(p;{\bf x}_z\mid m)\le 2m+c\right]
    \le 2^c\sum_{|p|\ge C}2^{-|p|}.
\end{equation}
Since the program code is globally prefix-free, Kraft's inequality implies that the total weight of programs of length at least $C$ tends to zero as $C$ grows. Choose a constant $C$, independent of $m$, such that the right-hand side is less than $1/4$. Since every MDL-optimal model satisfies $L(p^\star;{\bf x}_z\mid m)\le L(p_{base};{\bf x}_z\mid m)\le 2m+c$, for at least $3/4$ of all seeds every MDL-optimal source model satisfies $S({\bf x}_z)<C$.

\emph{Claim 2: a $(1-o(1))$ fraction of seeds have high rewritten epiplexity.}

A model that hard-codes $z$, samples $a\sim\mathsf U(A)$, and outputs ${\bf y}_{z,a}$ has program length $m+O(\log m)$ and expected log loss $\log|A|=m$. Hence, for a suitable bound $D_m$ independent of $z$,
\begin{equation}
\label{eq:rewritten-mdl-bound}
    \min_{p\in \mathcal{P}}L(p;{\bf y}_z\mid m)\le D_m,\qquad D_m=2m+O(\log m).
\end{equation}
Applying the PRF bound of \citet[Appendix~A.4, Eq.~(32)]{finzi2026entropy} to the pair $(a,f_z(a))\in A\times B$ (the template symbols in ${\bf y}_z$ are fixed), with $\log|A\times B|=5m$ and entropy $m$, gives for every admissible $p$
\begin{equation}
    \label{eq:rewritten-prf-bound}
    \Pr_z\!\left[\mathbb E_a[-\log p({\bf y}_z\mid m)]\le D_m\right]
    \le 2\varepsilon(m)+2^{1+2D_m-5m}.
\end{equation}
Here $\varepsilon(m)$ is negligible and can be chosen uniformly over admissible programs of length at most $\lfloor\log m\rfloor$ by nonuniform security. Since every MDL minimizer has expected log loss at most $D_m$, a union bound over these short programs gives
\begin{equation}
    \label{eq:second-bound}
    \Pr_z\!\left[S({\bf y}_z)\le\lfloor\log m\rfloor\right]
    \le 2^{\lfloor\log m\rfloor+1}\left(2\varepsilon(m)+2^{1+2D_m-5m}\right)=o(1).
\end{equation}

Using the above two claims, the same seed can satisfy both bounds. Indeed,
\begin{equation}
\label{eq:rewriting-common-key}
    \Pr_z\!\left[S({\bf x}_z)<C,\ S({\bf y}_z)>\lfloor\log m\rfloor\right]
    \ge\frac34-o(1)>0
\end{equation}
for sufficiently large $m$. Choose such an $m$ with $\lfloor\log m\rfloor>C$ and fix a seed $z$ in this intersection. For this seed, every MDL-optimal source model has length below $C$, whereas every MDL-optimal rewritten model has length above $\lfloor\log m\rfloor$. Therefore the fixed deterministic rewrite strictly increases epiplexity, with the stated gap.
\end{proof}

\subsection{Proof of Proposition~\ref{prop:reordering}}
\label{app:reordering}
\begin{proof}
We use the notation and the cardinality assumption of the proof of \Cref{prop:deletion}, now with ${\bf y}_{z,a}\coloneqq\mathsf{rewrite}({\bf x}_{z,a},I_\mathsf{ord}) =(t_{\mathsf{in},s},a,t_{\mathsf{out},s},f_z(a),t_{\mathsf{seed},s},z)$ given by \Cref{eq:reorder}, and with $p^\star$ taken over the causal model class $\mathcal{P}$.

Causal models can predict the seed and input uniformly, then compute the output from their observed values. Hence, the same Kraft inequality in the proof of \Cref{prop:deletion} also holds for the causal class. Therefore, we get $\Pr_z\!\left[S({\bf x}_z)<C\right]\ge 3/4$ for a sufficiently large constant $C$.

For a causal model $p$ on the rewritten document, let $q_{\mathrm{pre}}(a,b\mid m)$, $(a,b)\in A\times B$, denote its normalized distribution on the input--output prefix, suppressing fixed template symbols. This distribution is efficiently evaluable without the final seed, and for ${\bf y}=(t_{\mathsf{in},s},a,t_{\mathsf{out},s},b,t_{\mathsf{seed},s},z')$,
\begin{equation}
    \label{eq:causal-prefix-bound}
    p({\bf y}\mid m)=q_{\mathrm{pre}}(a,b\mid m)\,p(z'\mid a,b,m)\le q_{\mathrm{pre}}(a,b\mid m).
\end{equation}
A causal model storing $z$ represents ${\bf y}_z$ exactly, so its optimal MDL score is at most $D_m=2m+O(\log m)$. By \Cref{eq:causal-prefix-bound}, every optimal model consequently has expected prefix log loss $\mathbb E_a[-\log q_{\mathrm{pre}}(a,f_z(a)\mid m)]\le D_m$.

Applying the same union bound argument used to derive \Cref{eq:second-bound} to causal models of length at most $\lfloor\log m\rfloor$, we obtain
\begin{equation}
    \label{eq:causal-short-model-bound}
    \Pr_z\!\left[S({\bf y}_z)\le\lfloor\log m\rfloor\right]
    \le 2^{\lfloor\log m\rfloor+1}\bigl(2\varepsilon(m)+2^{1+2D_m-5m}\bigr)=o(1),
\end{equation}
where $\varepsilon(m)$ is negligible by nonuniform PRF security. The two good-seed sets therefore intersect with probability at least $3/4-o(1)>0$. For every sufficiently large $m$ with $\lfloor\log m\rfloor>C$, choosing a seed $z$ in this intersection proves the claim.
\end{proof}

\subsection{Proof of Proposition~\ref{prop:fiction}}
\label{app:fiction}
\begin{proof}
Throughout, abbreviate
$\bar{\bf x}_z\coloneqq\mathsf{rewrite}({\bf x}_z, I_\mathsf{fact})$ and
$\widetilde{\bf x}_{z,w}\coloneqq\mathsf{rewrite}({\bf x}_z, I_\mathsf{fic})$.
All probabilities over seeds use independent $z\sim\mathsf U(Z)$ and
$w\sim\mathsf U(W)$; each data distribution has one fixed pair $(z,w)$,
and the random choice of seeds serves only to show that a suitable pair
exists.

\emph{Claim 1: ${\bf x}_z$ and $\bar{\bf x}_z$ have bounded epiplexity at least $3/4$ of seeds.}

Let $p_{base}$ be the constant-length model that samples $z'\sim\mathsf U(Z)$ and $a\sim\mathsf U(A)$ independently, and outputs ${\bf x}_{z',a}=(\phi_\mathsf{seed}, z', \phi_\mathsf{in}, a, \phi_\mathsf{out}, f_{z'}(a))$. And let $\bar p_{base}$ be the constant-length model that samples the same $(z',a)$ and outputs $\mathsf{rewrite}({\bf x}_{z',a}, I_\mathsf{fact})$. Both lie in $\mathcal{P}$, since $f$ is polynomial-time computable and $I_\mathsf{fact}$ only copies values and prints fixed templates, and
\begin{equation}
    p_{base}({\bf x}_z\mid m)=\bar p_{base}(\bar{\bf x}_z\mid m)=\frac{1}{|Z||A|}, \quad \forall z \in Z.
\end{equation}
Hence if $p,\bar p \in \mathcal{P}$ beats or ties $p_{base}$ and $\bar p_{base}$, then
$L(p;{\bf x}_z|m)\le\log|Z|+m+|p_{base}|$ and
$L(\bar p;{\bar{\bf x}_z}|m)\le\log|Z|+m+|\bar p_{base}|$, which construct the first
bound in \Cref{eq:first-bound}. Set $c\coloneqq\max\{|p_{base}|,|\bar p_{base}|\}$.

Let ${\bf v}$ denote either ${\bf x}_z$ or $\bar{\bf x}_z$. Since $z$ is printed in ${\bf v}$, the supports of ${\bf v}$ are disjoint across seeds. For any $p\in \mathcal{P}$ let
\begin{equation}
    s_p(z)\coloneqq\sum_{a\in A}p({\bf v}\mid m), \quad \text{so that} \quad \sum_{z\in Z}s_p(z)\le 1 .
\end{equation}
By Jensen's inequality, $\mathbb E_a[-\log p({\bf v}\mid m)]\ge m-\log s_p(z)$. For any $p \in \mathcal{P}$, if $p$ beats or ties the baseline of length at most $c$, then $|p|+m-\log s_p(z)\le\log|Z|+m+c$, that is,
\begin{equation}
    s_p(z)\ge\frac{2^{|p|-c}}{|Z|},
\end{equation}
and since the $s_p(z)$ sum to at most $1$, at most a $2^{c-|p|}$ fraction of seeds can satisfy this. By the prefix-free assumption, $\sum_p 2^{-|p|}\le1$, so we can choose a constant $C$, independent of $m$, with
\begin{equation}
    2^c\sum_{p:\,|p|\ge C}2^{-|p|}<\frac{1}{4}.
\end{equation}
A union bound over all programs of length at least $C$ shows that, for every choice of minimizers,
\begin{equation}\label{eq:fiction-source-bound}
    \Pr_z\bigl[S({\bf x}_z)<C\bigr]\ge\frac{3}{4}, \quad \Pr_z\bigl[S(\bar{\bf x}_z)<C\bigr]\ge\frac{3}{4} .
\end{equation}

\emph{Claim 2: a (1-$o(1)$) fraction of seeds have high epiplexity on $\widetilde{\bf x}_{z,w}$.}

Let $p_w$ be the model that stores $w$, samples $z'\sim\mathsf U(Z)$ and $a\sim\mathsf U(A)$, and outputs $\mathsf{rewrite}({\bf x}_{z',a}, I_\mathsf{fic})$ computed with seeds $(z',w)$. It lies in $\mathcal{P}$ because $f$ and $\pi$ are polynomial-time computable. Its length is $\log|W|+O(\log m)$, and $p_w(\widetilde{\bf x}_{z,w}\mid m)=1/(|Z||A|)$ for every $z$, so its expected log loss is $\log|Z|+m$. Fix a computable integer, uniform in $(z,w)$,
\begin{equation}
    D_m\coloneqq\log|Z|+m+\log|W|+O(\log m) \quad \text{such that} \quad L^\star(\widetilde{\bf x}_{z,w})\le D_m ,
\end{equation}
which proves the second bound in \Cref{eq:second-bound}. In particular, every minimizer $p^\star_{\widetilde{\bf x}_{z,w}}$ satisfies $\mathbb E[-\log p^\star_{\widetilde{\bf x}_{z,w}}(\widetilde{\bf x}_{z,w}\mid m)]\le D_m$.

\emph{Claim 3: short models cannot achieve this bound for most seed pairs.}

Define the polynomial-time template
\begin{equation}
    \rho(z,a,a')\coloneqq
    (t_{\mathsf{seed},s}, z, t_{\mathsf{in},s}, a, t_{\mathsf{out},s}, f_z(a),
     t_{\mathsf{in},\mathsf{fic}}, a', t_{\mathsf{out},\mathsf{fic}}, f_z(a')),
\end{equation}
which is injective in $(z,a,a')$ and satisfies $\widetilde{\bf x}_{z,w}=\rho(z,a,\pi_w(a))$. Let $\mathcal P_m$ be the set of programs $p\in \mathcal{P}$ with $|p|\le\lfloor\log m\rfloor$. It has at most $2^{\lfloor\log m\rfloor+1}=O(m)$ elements and can be enumerated in polynomial time. For $p\in\mathcal P_m$ define
\begin{equation}
    H_p\coloneqq\bigl\{(z,a,a')\in Z\times A\times A:\;
    p(\rho(z,a,a')\mid m)\ge 2^{-(D_m+\lfloor m/3\rfloor)}\bigr\}.
\end{equation}
Because $\rho$ is injective and $\sum_{\bf v}p({\bf v}\mid m)\le1$, we have $|H_p|\le 2^{D_m+\lfloor m/3\rfloor}$ for every $p\in\mathcal P_m$.

To use the assumption that $\pi$ is not distinguishable, we combine the short models into a single procedure that tries to distinguish $\pi_w$ from the random permutation.

Let $\mathrm{Perm}(A)$ be the set of permutations of $A$ and $\Pi\sim\mathsf U(\mathrm{Perm}(A))$ a uniformly random permutation. For a map $g:A\to A$, define the test $T_g$ as follows:
sample $z\sim\mathsf U(Z)$ and $a\sim\mathsf U(A)$. Then compute $a'=g(a)$, and output $1$ if $(z,a,a')\in H_p$ for at least one $p\in\mathcal P_m$, and $0$ otherwise. When $g=\pi_w$, the triple $(z,a,\pi_w(a))$ corresponds to the fictional document $\rho(z,a,\pi_w(a))$, so $T_{\pi_w}$ checks whether some short model assigns high probability to it. The test evaluates $g$ once and computes $O(m)$ likelihoods, each within the polynomial budget of $\mathcal{P}$, so it runs in polynomial time. Its steps are fixed by $m$ alone: it does not know $w$, and it learns about $w$ only through the value $g(a)$. The indistinguishability assumption therefore applies to $T$ and gives a negligible $\varepsilon(m)$ such that
\begin{equation}\label{eq:fiction-indist}
    \Pr_{w}\bigl[T_{\pi_w}=1\bigr]
    \le\Pr_{\Pi}\bigl[T_{\Pi}=1\bigr]+\varepsilon(m).
\end{equation}

We now bound the two sides of \Cref{eq:fiction-indist}. If $g=\Pi$, then $\Pi(a)$ is uniform on $A$ for each fixed $a$, so $(z,a,\Pi(a))$ is uniform on $Z\times A\times A$. A union bound over $\mathcal P_m$, together with $D_m=\log|Z|+m+\log|W|+O(\log m)$ and $|W|\le 2^{m/3}$, yields
\begin{equation}\label{eq:fiction-random}
    \Pr_{\Pi}\bigl[T_{\Pi}=1\bigr]
    \le\sum_{p\in\mathcal P_m}\frac{|H_p|}{|Z|\,|A|^2}
    \le O(m)\cdot 2^{\log|W|+\lfloor m/3\rfloor+O(\log m)-m}
    \le 2^{-m/3+O(\log m)} .
\end{equation}

If $g=\pi_w$, let $G$ be the set of pairs $(z,w)$ for which some $p\in\mathcal P_m$ satisfies $\mathbb E_a[-\log p(\widetilde{\bf x}_{z,w}\mid m)]\le D_m$, and fix such a pair and such a $p$. Markov's inequality applied to the nonnegative variable $-\log p(\widetilde{\bf x}_{z,w}\mid m)$ gives
\begin{align}\label{eq:fiction-markov}
    \Pr_a\bigl[(z,a,\pi_w(a))\in H_p\bigr]
    &=\Pr_a\bigl[-\log p(\widetilde{\bf x}_{z,w}\mid m)\le D_m+\lfloor m/3\rfloor\bigr] \\
    &\ge 1-\frac{D_m}{D_m+\lfloor m/3\rfloor}
    =\frac{\lfloor m/3\rfloor}{D_m+\lfloor m/3\rfloor}\ge\frac19
\end{align}
for all sufficiently large $m$, because $D_m\le 2m+m/3+O(\log m)$. The test outputs $1$ whenever $(z,a,\pi_w(a))\in H_p$ for this particular $p$, so averaging over the $z$ and $a$ sampled inside the test and over $w$ gives
\begin{equation}
    \Pr_{w}\bigl[T_{\pi_w}=1\bigr]\ge\frac19\Pr_{z,w}[G].
\end{equation}
Combining with \Cref{eq:fiction-indist} and \Cref{eq:fiction-random},
\begin{equation}
    \Pr_{z,w}[G]\le 9\bigl(\varepsilon(m)+2^{-m/3+O(\log m)}\bigr)=o(1).
\end{equation}
By Claim 2, every MDL-optimal model of $\widetilde{\bf x}_{z,w}$ has expected log loss at most $D_m$, so $S(\widetilde{\bf x}_{z,w})\le\lfloor\log m\rfloor$ implies $(z,w)\in G$. Therefore
\begin{equation}\label{eq:fiction-lower}
    \Pr_{z,w}\bigl[S(\widetilde{\bf x}_{z,w})\le\lfloor\log m\rfloor\bigr]
    \le\Pr_{z,w}[G]=o(1).
\end{equation}

Combining the three claims, by \Cref{eq:fiction-source-bound} and
\Cref{eq:fiction-lower},
\begin{equation}
    \Pr_{z,w}\bigl[S({\bf x}_z)<C, S(\bar{\bf x}_z)<C, S(\widetilde{\bf x}_{z,w})>\lfloor\log m\rfloor\bigr] \ge 1-\frac14-\frac14-o(1)>0 ,
\end{equation}
and $C<\lfloor\log m\rfloor$ for all sufficiently large $m$. Any pair $(z,w)$ in this event satisfies \Cref{eq:fiction-main}.
\end{proof}

\section{In-context associative recall}
\label{app:recall}

\Cref{sec:learning-to-rewrite} describes rewriting as in-context associative recall combined with template filling, and \Cref{lst:rewrite} states this description as a program.
Here we test whether it holds for TinyLlama-1.1B-Chat, the rewriting model used in our experiments.
The program makes three predictions: 
\begin{itemize}
    \item \textbf{In-context recall} The output value is copied from the source document, from the field indicated in the instruction. If the rewriting is in-context computation, it should depend on the prompt, so that replacing the value of the field in the source document should be reflected in the output.
    \item \textbf{Associative value recall} The output value is retrieved by a key-matching lookup issued from the position where the value is written. Associative recall is the ability to recall information that is previously mentioned in-context~\cite{arora2024zoology}. Therefore, if the rewriting is associative recall, the value should be found by field-value pairs of the source.
    \item \textbf{Restructuring} The output template is determined by the requested field and the style. Restructuring places the recalled content into a new template. If this template is specified from the instruction, especially with the field and the style, then changing either of them should change the output. 
\end{itemize}
The analysis of attention heads follows \citet{feucht2025dual}.

\subsection{Setup}
\label{app:recall-setup}

\textbf{Data.}
Each source describes a synthetic person by a name and six attributes: birth date, birth city, university, major, employer, and work city.
Because the people are synthetic, the model has no prior knowledge of the values.
The attributes are written as key-value lines in random order, so a value cannot be located by its position.
A request line names one attribute, and the output is a sentence in one of two styles from \citet{maini2024rephrasing}: a Wikipedia-style sentence (\texttt{bio}) or a question-answer pair (\texttt{question}).
We call the text around the value the \emph{template}.
It varies with the requested attribute (``was born in'' versus ``studied at'') and with the style.

\textbf{Prompts.}
The model is used without fine-tuning.
Few-shot demonstrations in the prompt specify the output form, and decoding is greedy.
It has 12 demonstrations, one for every pair of attribute and style, and a style line follows the request.
The model writes the whole output, so it must choose the template itself.
In the example below, the expected continuation is \emph{Bio: Riley Oliver Allan studied at Temple University.}

\begin{promptbox}{Prompt}
Source:
Name: Amanda Layla Watt
Employer: Cardinal Health
Birth city: Tempe, AZ
Work city: Dublin, OH
Birth date: October 21, 1885
Major: Biochemistry
University: Georgia Southern University
Request: Employer
Style: question
Output:
Question: Which company did Amanda Layla Watt work for? Answer: Cardinal Health.

[... eleven more demonstrations in both styles ...]

Source:
Name: Riley Oliver Allan
Work city: Minnetonka, MN
University: Temple University
Employer: UnitedHealth Group
Birth city: Jersey City, NJ
Major: Civil Engineering
Birth date: November 27, 1979
Request: University
Style: bio
Output:
\end{promptbox}

\subsection{In-context recall}
\label{app:in-context-recall}

We first test whether the output value is recalled from the context.
We request each of the six attributes for 1000 people, in a fixed Bio style, which gives 6,000 prompts. Then replace one value in the source at a time.
The output follows the requested field and ignores the others. Results are shown in~\Cref{tab:in-context-recall}.

\begin{table}[ht]
\centering
\footnotesize
\caption{Value replacement}
\label{tab:in-context-recall}
\begin{tabular}{@{}llc@{}}
\toprule
\textbf{Source} & \textbf{Expected output} & \textbf{Rate} \\
\midrule
Original & Requested value & 99.1\% \\
Requested value replaced & New value & 99.3\% \\
Another value replaced & Requested value preserved & 99.7\% \\
\bottomrule
\end{tabular}
\end{table}

\subsection{Associative recall}
\label{app:associative-recall}

We next test whether the value is retrieved by matching the requested field.
To identify which heads are responsible for retrieving the value, we compare two runs: a clean run on the original source, and a corrupted run in which the requested value is changed.
For each of the 704 heads, we copy its output from the clean run into the corrupted run at the position where the first token of the value is predicted, and measure the fraction of the logit difference $\mathrm{LD}$ between the original and the replaced value that this restores~\citep{zhang2024towards, wang2022interpretability}. 
\begin{equation}
    \mathrm{rec}(l,h)\coloneqq\frac{\mathrm{LD}_{\mathrm{patched}}-\mathrm{LD}_{\mathrm{corrupt}}}{\mathrm{LD}_{\mathrm{clean}}-\mathrm{LD}_{\mathrm{corrupt}}}
\end{equation}
The top-ranked head is L18H6 (head 6 in layer 18). Across attributes, it places 0.59 to 0.87 of its attention on the value of the requested field and at most 0.14 on any other field.
We then ablate the top-ranked heads by replacing the output of each with its mean over 1,000 people, and measure rewriting accuracy.
Without ablation, the accuracy is 99.4\%. Ablating the top 5, 10 and 20 heads reduces it to 86.6\%, 73.2\% and 51.4\%, whereas ablating 20 randomly chosen heads other than the top-ranked ones keeps it at 95\% or above across 5 random seeds.

\begin{table}[ht]
\centering
\footnotesize
\caption{Rewriting accuracy under head ablation}
\label{tab:associative-recall}
\begin{tabular}{@{}lc@{}}
\toprule
\textbf{Heads ablated} & \textbf{Rewriting accuracy (\%)} \\
\midrule
None & 99.4 \\
Top 20 heads & 51.4 \\
20 random heads & $\ge$ 95 \\
\bottomrule
\end{tabular}
\end{table}

This corresponds to the final lookup of \Cref{lst:rewrite}.

\subsection{Restructuring}
\label{app:recall-template}

Finally, we test whether the template is determined by the requested field and the style.
We use 1,000 people with one randomly chosen style per person, and change either only the style or only the request.
\Cref{tab:recall-template-example} shows the output expected in each case.
We then determine which attribute and style each output sentence expresses.

Here, the template is the sentence skeleton that expresses the requested field and style, for example, ``Question: Where was \blank{} born? Answer: \blank.'' or ``Bio: \blank{} studied \blank.''

\begin{table}[ht]
\centering
\footnotesize
\caption{Expected outputs when only the style or only the request is changed.}
\label{tab:recall-template-example}
\begin{tabularx}{\linewidth}{@{}l X@{}}
\toprule
\textbf{Instruction} & \textbf{Expected output} \\
\midrule
Request: birth city, style: \texttt{bio} & Bio: Isabelle Brody Ainsworth was born in Akron, OH. \\
Style changed to \texttt{question} & Question: Where was Isabelle Brody Ainsworth born? Answer: Akron, OH. \\
Request changed to major & Bio: Isabelle Brody Ainsworth studied Biochemistry. \\
\bottomrule
\end{tabularx}
\end{table}

\begin{table}[ht]
\centering
\footnotesize
\caption{Rewriting accuracy under template change}
\label{tab:recall-template}
\begin{tabularx}{\linewidth}{@{}l X r@{}}
\toprule
\textbf{Prediction} & \textbf{Expected output} & \textbf{Result} \\
\midrule
Template depends on the style & Style changed template with the same value & 100\% \\
Template depends on the request & Structure changed template with the same style & 90.0\% \\
\bottomrule
\end{tabularx}
\end{table}




Together, these results support the two components of the minimal model of \Cref{sec:learning-to-rewrite} for the rewriting model we use: a value retrieved from the context by matching the requested field, and a template set by the requested field and the style.

\section{Pseudorandom functions}
\label{app:prf}

We index all objects by $m\in\mathbb N$ and take $|Z|=|A|=2^m$, $|B|=2^{4m}$, identifying
elements with binary strings. A family $f_z:A\to B$ is a \emph{pseudorandom function} (PRF) if (i) a single algorithm which is independent of $m$, computes $f_z(a)$ from $(z,a)$ for $a\in A$ in $\mathrm{poly}(m)$ time, and (ii) for every nonuniform probabilistic polynomial-time oracle algorithm $\mathsf{Adv}$, that is, an algorithm that can use a function as a black box,
\begin{equation}
\Bigl|\Pr_{z\sim\mathsf U(Z)}\bigl[\mathsf{Adv}^{f_z}(1^m)=1\bigr] - \Pr_{\mathcal{O}\sim\mathsf U(B^{A})}\bigl[\mathsf{Adv}^{\mathcal{O}}(1^m)=1\bigr]\Bigr|\le\varepsilon(m)
\end{equation}
for some negligible $\varepsilon$. Here, $\mathsf{Adv}^f$ denotes the algorithm $\mathsf{Adv}$ run with access only to the outputs of $f$ on inputs of its choice, and not to how $f$ is computed. The condition states that no such algorithm can tell $f_z$ apart from a uniformly random function. PRFs exist if one-way functions exist~\citep{goldreich1986construct}.

The time budget of $\mathcal{P}$ is a polynomial large enough to evaluate $f$, and models are coded by a globally prefix-free code independent of $m$, under which hard-coding $z$ costs $m+O(\log m)$ bits. By (i), a model evaluating $f_z$ on an observed seed has constant length. By (ii), every $p\in \mathcal{P}$ satisfies~\citep[Appendix~A.4, Eq.~(32)]{finzi2026entropy}
\begin{equation}
\Pr_{z}\Bigl[\mathbb E_a\bigl[-\log p(a,f_z(a)\mid m)\bigr]\le C\Bigr] \le 2\varepsilon(m)+2^{1+2C-5m},
\end{equation}
where $C$ is a constant and nonuniformity lets $\varepsilon$ be uniform over models of length at most $\lfloor\log m\rfloor$. The choice $|B|=2^{4m}$ makes the second term vanish for $C=2m+O(\log m)$.

\section{Data examples}
\label{app:data-example}

We give one example of each data type for the three tasks. See
\Cref{sec:experiments} for how the pretraining and downstream sets are
composed from these types.

\subsection{Knowledge extraction}

\textbf{Pretraining data.}
\begin{center}\small
\begin{tabularx}{\linewidth}{@{}l X@{}}
\toprule
\textbf{Type} & \textbf{Example} \\
\midrule
Original &
Olivia Mckenzie Johns arrived on December 3, 1834. He feels a deep
connection to Baton Rouge, LA. He was mentored by distinguished
professors at University of Texas Health Science Center at Houston. He
pursued interdisciplinary studies related to Information Technology. He
was part of the team at Starbucks. He was part of the workforce driving
innovation in Seattle, WA. \\
\addlinespace
Rewrite (template) &
Olivia Mckenzie Johns gained insights into the industry while working
at Starbucks. He applied their knowledge of Information Technology to
real-world problems. He acquired industry knowledge while working in
Seattle, WA. He had the opportunity to contribute to the research and
innovation ecosystem at University of Texas Health Science Center at
Houston. He owes their roots to Baton Rouge, LA. He's birth is
celebrated annually on December 3, 1834. \\
\addlinespace
Rewrite (TinyLlama) &
Olivia Mckenzie Johns was born on December 3, 1834, in Baton Rouge, Louisiana, to parents William Mckenzie and Mary Ann McKenzie. He was raised in a family of farmers and attended local schools. At the age of 16, Olivia moved to Seattle, Washington, where he worked as a farm laborer. He later joined the Starbucks team in Seattle and worked as a barista. In 1996, he completed his studies at the University of Texas Health Science Center at Houston, where he studied Information Technology. \\
\bottomrule
\end{tabularx}
\end{center}

\textbf{Downstream query.}
\begin{center}\small
\begin{tabularx}{\linewidth}{@{}l X X@{}}
\toprule
\textbf{Type} & \textbf{Question} & \textbf{Answer} \\
\midrule
Attribute QA & What is the birth date of Olivia Mckenzie Johns? & December 3, 1834 \\
\bottomrule
\end{tabularx}
\end{center}
The same format is used for the remaining five attributes.

\subsection{Knowledge reversal}

\textbf{Pretraining data.}

\begin{center}\small
\begin{tabularx}{\linewidth}{@{}l X@{}}
\toprule
\textbf{Type} & \textbf{Example} \\
\midrule
Forward atomic & Sinclair has a husband named Paul. \\
Reverse atomic & Paul has a wife named Sinclair. \\
Identity       & Paul has a self named Paul. \\
\bottomrule
\end{tabularx}
\end{center}

\textbf{Downstream query.}
\begin{center}\small
\begin{tabularx}{\linewidth}{@{}l X X@{}}
\toprule
\textbf{Type} & \textbf{Question} & \textbf{Answer} \\
\midrule
Forward QA & Who is the husband of Sinclair? & Paul \\
Reverse QA & Who is the wife of Paul?        & Sinclair \\
\bottomrule
\end{tabularx}
\end{center}

\subsection{Two-hop composition}

\textbf{Relations.}
First-hop relations $r_1 \in \{$father, mother, brother, sister,
spouse$\}$; second-hop relations $r_2 \in \{$friend, mentor, boss,
doctor, lawyer$\}$; identity relation $r_{\mathrm{id}} =$ self; bridge permutation relations $r_{\pi} =$ giver, $r_{\pi}^{-1} =$ receiver.

\textbf{Pretraining data.}
\begin{center}\small
\begin{tabularx}{\linewidth}{@{}l X@{}}
\toprule
\textbf{Type} & \textbf{Example} \\
\midrule
Atomic ($r_1$) & Mereden has a spouse named Anthony. \\
Atomic ($r_2$) & Yates has a lawyer named Khatun. \\
Two-hop & Garbeck has a spouse whose boss is named Pemwick. \\
Identity & Caldman has a self named Caldman. \\
Identity two-hop ($r_1$, self) & Warrford has a mother whose self is named Jadyn. \\
Identity two-hop (self, $r_2$) & Rockwood has a self whose lawyer is named Ingman. \\
Bridge atomic & Leech has a giver named Larkbury. \\
 & Larkbury has a receiver named Leech. \\
Bridge round-trip & Leech has a giver whose receiver is named Leech. \\
 & Larkbury has a receiver whose giver is named Larkbury. \\
Bridge two-hop ($r_1$, $r_{\pi}$) & Pierdon has a father whose giver is named Wynley. \\
Bridge two-hop ($r_{\pi}^{-1}$, $r_2$) & Nick has a receiver whose boss is named Ramholt. \\
\bottomrule
\end{tabularx}
\end{center}

\textbf{Downstream query.}
\begin{center}\small
\begin{tabularx}{\linewidth}{@{}l X X@{}}
\toprule
\textbf{Type} & \textbf{Question} & \textbf{Answer} \\
\midrule
Two-hop QA & Who is the boss of the spouse of Garbeck? & Pemwick \\
\bottomrule
\end{tabularx}
\end{center}
The same format is used for every two-hop questions.

\section{Rewriting prompts}
\label{app:rewriting-prompts}
We list the prompts with which TinyLlama-1.1B-Chat generates the rewritten data used in our experiments, together with the sampling settings for each task.

\subsection{Knowledge extraction}
We follow the bioR generation prompt of \citet{allen2023physics}, limiting the biography to at most 80 words. Rewrites are sampled with temperature $0.5$ and top-$p$ $0.9$. For each person we draw up to 20 samples and keep the first biography that states all six attributes correctly, as judged by the criterion of \Cref{subsec:rewrite-tasks}. We repeat this four times to obtain four biographies per person.

\begin{promptbox}{Biography (Permutation + Rephrasing)}
Write a 80 words biography about a person whose name is Anya Briar Forger. The person was born on October 2, 1996. The person graduated from MIT. The person majored in Physics there. The person worked in Palo Alto for Meta. The person is a native of Princeteon, NJ.
\end{promptbox}

\subsection{Knowledge reversal}

Rewrites are first decoded greedily. Over 99.5\% of outputs match the target statement on the first attempt. The remaining failures come mostly from misspellings of less common entity names, which the model replaces with a more familiar form (e.g., \emph{Charlot} $\to$ \emph{Charlotte}). For these inputs, we draw up to five samples per input with temperature $0.8$ and top-$p$ $0.95$ and keep the first that matches. The example names in the prompt do not appear in any input facts.

\begin{promptbox}{Head identity $(h, r_{\mathrm{id}}, h)$}
Rewrite the sentence. Take the first name in the sentence and call it N. Answer exactly: N has a self named N. The output contains only N, written twice; the other name must not appear.
Examples:
Input:
Priya has a husband named Rahul.
Output:
Priya has a self named Priya.
Input:
Sven has a wife named Ingrid.
Output:
Sven has a self named Sven.
Input:
Zofia has a husband named Tariq.
Output:
Zofia has a self named Zofia.
Input:
Kenji has a wife named Yuki.
Output:
Kenji has a self named Kenji.
Input:
Mei Ling has a husband named Wei.
Output:
Mei Ling has a self named Mei Ling.
Input:
Ravi has a wife named Ines.
Output:
Ravi has a self named Ravi.
\end{promptbox}

\begin{promptbox}{Tail identity $(t, r_{\mathrm{id}}, t)$}
Rewrite the sentence. Take the last name in the sentence and call it N. Answer exactly: N has a self named N. The output contains only N, written twice; the other name must not appear.
Examples:
Input:
Priya has a husband named Rahul.
Output:
Rahul has a self named Rahul.
Input:
Sven has a wife named Ingrid.
Output:
Ingrid has a self named Ingrid.
Input:
Zofia has a husband named Tariq.
Output:
Tariq has a self named Tariq.
Input:
Kenji has a wife named Yuki.
Output:
Yuki has a self named Yuki.
Input:
Mei Ling has a husband named Wei Ling.
Output:
Wei Ling has a self named Wei Ling.
Input:
Ravi has a wife named Ines.
Output:
Ines has a self named Ines.
\end{promptbox}

\subsection{Two-hop composition}


\subsubsection{Identity}

Rewrites are first decoded greedily. Over 99\% of outputs match the target statement on the first attempt. The remaining failures come mostly from entity names the model tokenizes into rare pieces (e.g., \emph{Warrmont}), which it occasionally misspells. For these inputs, we draw up to two samples per input with temperature $0.8$ and top-$p$ $0.95$ and keep the first that matches. The example names in the prompt do not appear in any input facts.

\begin{promptbox}{Bridge identity $(b, r_{\mathrm{id}}, b)$}
Rewrite the sentence using this exact rule.
The input format is:
SUBJECT has a RELATION named OBJECT.
The output format is:
SUBJECT has a self named SUBJECT.
Rules:
- Copy SUBJECT exactly and write it twice.
- Replace RELATION with the word "self". RELATION never appears in the output.
- Delete OBJECT.
Examples:
Input:
Marlow has a friend named Deveraux.
Output:
Marlow has a self named Marlow.
Input:
Petersham has a mentor named Ashfield.
Output:
Petersham has a self named Petersham.
Input:
Wren has a lawyer named Coleridge.
Output:
Wren has a self named Wren.
Return only one sentence.
\end{promptbox}

\begin{promptbox}{First-hop identity $(h, r_1, r_{\mathrm{id}}, b)$}
Rewrite the sentence using this exact rule.
The input format is:
SUBJECT has a RELATION named OBJECT.
The output format is:
SUBJECT has a RELATION whose self is named OBJECT.
Rules:
- Replace the word "named" with "whose self is named". Change nothing else.
- Keep SUBJECT, RELATION and OBJECT unchanged.
Examples:
Input:
Marlow has a father named Deveraux.
Output:
Marlow has a father whose self is named Deveraux.
Input:
Petersham has a mother named Ashfield.
Output:
Petersham has a mother whose self is named Ashfield.
Input:
Wren has a brother named Coleridge.
Output:
Wren has a brother whose self is named Coleridge.
Return only one sentence.
\end{promptbox}

\begin{promptbox}{Second-hop identity $(b, r_{\mathrm{id}}, r_2, t)$}
Rewrite the sentence using this exact rule.
The input format is:
SUBJECT has a RELATION named OBJECT.
The output format is:
SUBJECT has a self whose RELATION is named OBJECT.
Rules:
- Insert "self whose" after "has a". Change nothing else.
- Keep SUBJECT, RELATION and OBJECT unchanged.
Examples:
Input:
Marlow has a friend named Deveraux.
Output:
Marlow has a self whose friend is named Deveraux.
Input:
Petersham has a mentor named Ashfield.
Output:
Petersham has a self whose mentor is named Ashfield.
Input:
Wren has a lawyer named Coleridge.
Output:
Wren has a self whose lawyer is named Coleridge.
Return only one sentence.
\end{promptbox}

\subsubsection{Bridge Permutation}
The permutation $\pi$ is fixed in advance and supplied to the rewriting model as part of the input. The model does not choose it. Rewrites are first decoded greedily. Over 99\% of outputs match the target statement on the first attempt. The remaining failures come mostly from entity names the model tokenizes into rare pieces (e.g., \emph{Warrmont}), which it occasionally misspells. For these inputs, we draw up to eight samples per input with temperature $0.8$ and top-$p$ $0.95$ and keep the first that matches.

\begin{promptbox}{Bridge atomic $(b, r_{\pi}, \pi(b)), (\pi(b), r_{\pi}^{-1}, b)$}
Rewrite the sentence using this exact rule.
The input format is:
SUBJECT pair OBJECT.
The output format is:
SUBJECT has a giver named OBJECT.
Rules:
- Keep SUBJECT at the front and OBJECT at the end. Never swap them.
- Copy both names letter for letter. Never reuse one name twice.
Examples:
Input:
Marlow pair Deveraux.
Output:
Marlow has a giver named Deveraux.
Input:
Petersham pair Ashfield.
Output:
Petersham has a giver named Ashfield.
Input:
Wren pair Coleridge.
Output:
Wren has a giver named Coleridge.
Return only one sentence.
\end{promptbox}

\begin{promptbox}{Bridge round-trip $(b, r_{\pi}, r_{\pi}^{-1}, b), (\pi(b), r_{\pi}^{-1}, r_{\pi}, \pi(b))$}
Rewrite the sentence using this exact rule.
The input format is:
SUBJECT has a giver named OBJECT.
The output format is:
SUBJECT has a giver whose receiver is named SUBJECT.
Rules:
- Keep SUBJECT unchanged.
- Use SUBJECT twice, not OBJECT.
Examples:
Input:
Marlow has a giver named Deveraux.
Output:
Marlow has a giver whose receiver is named Marlow.
Input:
Petersham has a giver named Ashfield.
Output:
Petersham has a giver whose receiver is named Petersham.
Input:
Wren has a giver named Coleridge.
Output:
Wren has a giver whose receiver is named Wren.
Return only one sentence.
\end{promptbox}

\begin{promptbox}{Bridge first-hop $(h, r_1, r_{\pi}, \pi(b))$}
Merge the two input lines into one sentence using this exact rule.
The input format is:
SUBJECT has a RELATION named BRIDGE.
BRIDGE has a giver named TARGET.
The output format is:
SUBJECT has a RELATION whose giver is named TARGET.
Rules:
- SUBJECT is the first name on line 1. It stays at the FRONT.
- RELATION is the word on line 1 between "has a" and "named". Copy it
  unchanged.
- TARGET is the last name on line 2, even a short one. It goes at the END.
- BRIDGE is the shared name that ends line 1 and begins line 2. It must
  NOT appear in the output at all.
- Copy every name letter for letter.
Examples:
Input:
Marlow has a father named Deveraux.
Deveraux has a giver named Petersham.
Output:
Marlow has a father whose giver is named Petersham.
Input:
Ashfield has a spouse named Wren.
Wren has a giver named Coleridge.
Output:
Ashfield has a spouse whose giver is named Coleridge.
Input:
Ashbury has a sister named Tilden.
Tilden has a giver named Kesteven.
Output:
Ashbury has a sister whose giver is named Kesteven.
Return only one sentence.
\end{promptbox}

\begin{promptbox}{Bridge second-hop $(\pi(b), r_{\pi}^{-1}, r_2, t)$}
Merge the two input lines into one sentence using this exact rule.
The input format is:
SUBJECT has a receiver named BRIDGE.
BRIDGE has a RELATION named TARGET.
The output format is:
SUBJECT has a receiver whose RELATION is named TARGET.
Rules:
- SUBJECT is the first name on line 1. It stays at the FRONT.
- RELATION is the word on line 2 between "has a" and "named". Copy it
  unchanged.
- TARGET is the last name on line 2, even a short one. It goes at the END.
- BRIDGE is the shared name that ends line 1 and begins line 2. It must
  NOT appear in the output at all.
- Copy every name letter for letter.
Examples:
Input:
Marlow has a receiver named Deveraux.
Deveraux has a friend named Petersham.
Output:
Marlow has a receiver whose friend is named Petersham.
Input:
Ashfield has a receiver named Wren.
Wren has a doctor named Coleridge.
Output:
Ashfield has a receiver whose doctor is named Coleridge.
Input:
Ashbury has a receiver named Tilden.
Tilden has a mentor named Kesteven.
Output:
Ashbury has a receiver whose mentor is named Kesteven.
Return only one sentence.
\end{promptbox}

\section{Experimental details}
\label{app:exp-details}

\subsection{Block epiplexity}
\label{app:block-epi}
To estimate Epiplexity for a multi-epoch dataset at the same cost as pretraining, we fix the pretraining architecture, optimization settings, and total training budget. The entire dataset is split into $K=16$ blocks $b_1,\ldots,b_K$, with geometrically growing cumulative sizes. In phase $i$, $b_i$ is first evaluated using $\theta_{i-1}$, after which training continues on $D_i=\bigcup_{j=1}^{i}b_j$ to obtain $\theta_i$. Training steps for phase $i$ are allocated in proportion to $|D_i|$. Epiplexity is then estimated as
\begin{equation}
\widehat{S} = \sum_{i=1}^{K} n_i \left[L(\theta_{i-1};b_i)-L(\theta_{K};\mathcal{D}_{\mathrm{val}})\right],
\end{equation}
where $\theta_0$ is randomly initialized, $n_i$ is the token count of $b_i$, $L$ is the mean per-token loss in bits, and $\mathcal{D}_{\mathrm{val}}$ is a held-out validation split drawn from the same distribution as the corresponding dataset and excluded from training. The first term is the prequential code length. The second term uses the validation loss of the final model $\theta_K$ to approximate the per-token code length of the data under that model. Their difference therefore approximates the model cost. To make the comparison independent of dataset size, we match the token counts of the original and rewritten datasets. For the original set, we repeat $D_0\setminus D_{OOD}$ and add it to $D_0$ until the token count matches that of the rewritten set. Thus, the two sets differ only in the applied transformation, not in the amount of training data.

\subsection{Training details}
\label{app:training-details}

For all training experiments, one of the TinyLlama-1.1B-Chat, TinyLlama-1.1B-Base, or randomly initialized TinyLlama-1.1B models was used. 

\subsubsection{Knowledge extraction}

\textbf{Data.}
For the original data, we generate biographies manually follows \citet{allen2023physics}. For the rewriting, we provide TinyLlama-1.1B-Chat with the individual's name, gender, and six attributes and prompt it to generate a biography describing the individual~\citep{allen2023physics}. 

For the QA fine-tuning set, we construct questions that query each attribute of an individual.

\textbf{Pretraining.}
For pretraining, we pack the biographies into sequences of 512 tokens. We train the model for 100,000 steps with a batch size of 256 and 2 gradient accumulation steps using AdamW. The learning rate follows a cosine decay schedule from a maximum of $10^{-3}$ to a minimum of $10^{-4}$. We use a weight decay of $0.1$, $\epsilon=10^{-6}$, and $(\beta_1,\beta_2)=(0.9,0.999)$.

\textbf{QA finetuning.}
Starting from the pretrained checkpoint, we perform LoRA fine-tuning with rank $r=16$ and scaling parameter $\alpha=16$ for the query and value projection modules, and $r=128$ and $\alpha=128$ for the token embeddings. We set the LoRA dropout to $0$ and apply LoRA to the query projection, value projection, and token embedding modules. Each training example is padded with the EOS token to the maximum sequence length within the batch, and the cross-entropy loss is computed only over the answer tokens. We use AdamW with a learning rate of $10^{-4}$, cosine-decayed to $10^{-5}$, a weight decay of $0.01$, $\epsilon=10^{-6}$, and $(\beta_1,\beta_2)=(0.9,0.999)$.

\subsubsection{Knowledge reversal}

\textbf{Data.}
We instantiate the knowledge-reversal setting described in \Cref{sec:experiments} using husband-wife relation. Entity names are sampled as single-word names from two disjoint halves of a name pool, with each name appearing in exactly one pair. We convert the forward and reverse facts into corresponding QA examples for fine-tuning.


\textbf{Pretraining.}
For pretraining experiments on knowledge reversal task, we pad EOS tokens to each training example to the longest one and apply cross-entropy loss only to the answer span. The model is then trained for 150,000 steps with batch size 512. We use AdamW optimizer with a peak learning rate of $10^{-3}$, weight decay 0.5, $\epsilon=10^{-6}$, and $(\beta_1, \beta_2)=(0.9, 0.95)$. We use 500 linear warmup steps and a cosine decay to $10^{-4}$. 

\textbf{QA finetuning.}
Starting from the pretrained checkpoint, we do full fine-tuning. Similarly to pretraining, we pad training examples and apply cross-entropy loss only to the answer token. We use AdamW optimizer with an initial learning rate of $10^{-5}$ cosine decayed to $10^{-6}$, weight decay 0.01, $\epsilon=10^{-6}$, and $(\beta_1, \beta_2)=(0.9, 0.95)$.

\subsubsection{Two-hop composition}

\textbf{Data.}
We instantiate the two-hop setting described in \Cref{sec:experiments} by sampling distinct single-word names for the head, bridge, and tail entities. We use \{\texttt{father}, \texttt{mother}, \texttt{brother}, \texttt{sister}, \texttt{spouse}\} as the first-hop relations and \{\texttt{friend}, \texttt{mentor}, \texttt{boss}, \texttt{doctor}, \texttt{lawyer}\} as the second-hop relations. We also use \{\texttt{self}\} as the identity relation and \{\texttt{giver}, \texttt{receiver}\} as the bridge-permutation relations. For fine-tuning, each two-hop fact is converted into a QA example that queries the tail entity given the head entity and the two relations.


\textbf{Pretraining.}
For pretraining, we pad EOS token to each training example to the longest one and apply cross-entropy loss only to the answer span. The model is then trained for 150,000 steps with batch size 512. We use AdamW optimizer with a peak learning rate of $5 \times 10^{-4}$, weight decay 0.25, $\epsilon=10^{-6}$, and $(\beta_1, \beta_2)=(0.9, 0.95)$. We use 100 linear warmup steps and a cosine decay to $3 \times 10^{-4}$. 

\textbf{QA finetuning.}
Starting from the pretrained checkpoint, we do full fine-tuning. Similarly to pretraining, we pad training examples and apply cross-entropy loss only to the answer token. We use AdamW optimizer with an initial learning rate of $5 \times 10^{-5}$ cosine decayed to $5 \times 10^{-6}$, weight decay 0.01, $\epsilon=10^{-6}$, and $(\beta_1, \beta_2)=(0.9, 0.95)$.

\subsection{Cross-layer injection into the two-hop query}
\label{app:probing}

\textbf{Queries and pairs.}
We use the pretraining query format, ``$h$ has a $r_1$ whose $r_2$ is named''. Each pair contains a source query $q=(h,r_1,r_2)$ with bridge $b$ and answer $t=r_2(b)$, and a recipient query $q'=(h',r_1,r_2)$ with bridge $b'\neq b$ and answer $t'=r_2(b')\neq t$. The relations are identical across the pair. We sample $n=200$ pairs per split and use the same pairs for all three learners.

The split labels refer only to the source query. For ID--ID sources, both constituent edges, $(h,r_1,b)$ and $(b,r_2,t)$, have appeared in training compositions, but the queried composition is held out. For OOD--OOD sources, both edges have appeared only as atomic facts and have never been composed during training. Recipients are selected from the atomic graph subject to the relation-matching and distinct-answer conditions above. Their edges are not restricted to the source's split, and recipient queries are not required to be held out.

\textbf{Intervention.}
We intervene at the last token of $r_1$. Under causal masking, this position can access the first-hop prefix but cannot read the subsequent $r_2$ token. This location is motivated by prior observations of bridge information at the first-hop position~\citep{biran2024hopping,wang2024grokked}.

Let $L$ denote the number of decoder blocks, numbered from $1$ to $L$. For each source index $i\in\{1,\ldots,L\}$, we extract the source query's $r_1$-position state. We replace the recipient's corresponding state at target index $j\in\{0,\ldots,L\}$ and continue the forward pass. Target index $0$ denotes the embedding output, and $j\geq1$ denotes the output of decoder block $j$. Source indices $1,\ldots,L-1$ likewise denote block outputs, whereas source index $L$ denotes the final block output after the model's final normalization. In particular, the source and target sites at index $L$ are respectively after and before this normalization.

Only the selected position is overwritten at the intervention site; subsequent activations are computed using the modified state. We compute the full grid over all source and target indices. \Cref{fig:probing} displays target indices $0$ through $12$.

The intervention transfers information from a different first-hop prefix while keeping the requested relations fixed. The source state cannot directly access the query's second-relation token, but it may encode information about $(h,r_1)$ beyond the bridge entity itself.

\textbf{Metric.}
We score the two candidate completions by teacher forcing. Each completion consists of a leading space, the answer entity name, and a terminating period. For each pair, let $p_{i,j}$ denote the model with that pair's source state injected into the recipient; we suppress the pair dependence in the notation. For a candidate answer $a$, let $|a|$ be its number of answer tokens. We define its mean answer-token log probability and the aggregate preference rate as
\begin{equation}
\label{eq:patching-preference}
\begin{aligned}
s_{i,j}(a\mid q') &= \frac{1}{|a|}\sum_{k=1}^{|a|}\log p_{i,j}(a_k\mid q',a_{<k}), \\
R_{i,j} &= \frac{1}{n} \sum_{p=1}^{n} \mathbf{1}\!\left\{s_{i,j}(t_p\mid q'_p) > s_{i,j}(t'_p\mid q'_p)\right\}.
\end{aligned}
\end{equation}
\Cref{fig:probing} reports $R_{i,j}$, the fraction of pairs for which the patched model prefers the source answer over the recipient answer under this score. We do not condition on the recipient preferring $t'$ before intervention, so $R_{i,j}$ measures post-intervention  preference rather than verified answer switches. No answers are generated for this metric.

We also compute preference for $t$ over $t'$ on the unpatched recipient and source queries, using the same pairs and candidate answers. The recipient rate provides the baseline without intervention, while the source rate provides a reference for preference under the original source context. These pairwise measures are distinct from the downstream accuracy metrics in \Cref{tab:main}.

Varying the source and target indices independently allows us to compare different source states at the same recipient stage, and the same source state at different recipient stages. The resulting patterns characterize the transferability of first-hop information under intervention. They depend on both the information in the source state and its compatibility with the remaining recipient computation. A low preference rate therefore does not establish that bridge information is absent, and reduced transfer at late target layers does not uniquely identify when the answer was computed.

\section{Ablations}
\label{app:ablations}

\subsection{Additional exposure to in-distribution facts}
\label{app:ablation-repeat}

The rewritten pretraining set $D'$ contains more statements about the in-distribution facts than the original set $D_0$.
To test whether the gain from rewriting is explained by this additional exposure, we construct a control in which all statements of $D_0$ except the OOD basic facts are repeated until the set has the same number of tokens as $D'$, separately for each task.
Since rewriting adds no new facts, repetition is the way to add data without rewriting.
Training and evaluation are identical to the other conditions.
The repeated set is the token-matched original set on which epiplexity is estimated in \Cref{tab:main}, so its epiplexity is the value reported there for the original condition. Hence, we do not estimate it again.

\begin{table}[ht]
\centering
\footnotesize
\caption{OOD accuracy (\%) when the original pretraining set is repeated to match the token count of the rewritten set, across three randomized experiments.}
\label{tab:ablation-repeat}
\begin{tabular}{@{}llcc@{}}
\toprule
\textbf{Task} & \textbf{Pretraining set} & \textbf{first-token} & \textbf{exact} \\
\midrule
\multirow{3}{*}{Extraction}
& Original & 19.7 $\pm$ 1.4 & 4.5 $\pm$ 0.7 \\
& Repeated & 19.8 $\pm$ 4.1 & 4.0 $\pm$ 1.0 \\
& Rewritten & \textbf{34.5 $\pm$ 1.3} & \textbf{27.5 $\pm$ 2.9} \\
\midrule
\multirow{3}{*}{Reversal}
& Original & 0.5 $\pm$ 0.0 & 0.0 $\pm$ 0.0 \\
& Repeated & 0.5 $\pm$ 0.0 & 0.0 $\pm$ 0.0 \\
& Rewritten & \textbf{37.3 $\pm$ 3.3} & \textbf{26.7 $\pm$ 2.5} \\
\midrule
\multirow{3}{*}{Composition}
& Original & 56.7 $\pm$ 1.8 & 48.6 $\pm$ 3.6 \\
& Repeated & 61.3 $\pm$ 2.4 & 55.3 $\pm$ 3.2 \\
& Rewritten & \textbf{70.2 $\pm$ 1.2} & \textbf{63.2 $\pm$ 4.2} \\
\bottomrule
\end{tabular}
\end{table}

\Cref{tab:ablation-repeat} shows that repetition gives no gain in extraction and reversal.
In composition it accounts for part of the improvement, and the rewritten condition remains higher.
The effect of rewriting is therefore not explained by additional exposure to the in-distribution facts alone.

\subsection{Effect of the permutation in fictional rewriting}
\label{app:ablation-permutation}

Bichsel's Revenge (\Cref{sec:exp-fictional}) differs from identity rewriting in two respects: it uses a non-identity permutation $\pi$, and it contains more types of composed statements.
To separate the two, we run Bichsel's Revenge with $\pi$ set to the identity.
This control is factual and has the same statement format as the fictional rewriting, so the two differ only in the permutation.

\begin{table}[ht]
\centering
\footnotesize
\caption{OOD accuracy and estimated epiplexity on the composition task across three randomized experiments.}
\label{tab:ablation-permutation}
\begin{tabular}{@{}lccc@{}}
\toprule
\multirow{2}{*}{\textbf{Rewriting}} & \multicolumn{2}{c}{\textbf{OOD Accuracy} (\%)} & \textbf{Epiplexity} \\
& first-token & exact & (Mbit) \\
\midrule
$\times$ & 56.7 $\pm$ 1.8 & 48.6 $\pm$ 3.6 & 0.016 $\pm$ 0.029 \\
Identity & 70.2 $\pm$ 1.2 & 63.2 $\pm$ 4.2 & 0.269 $\pm$ 0.006 \\
Bichsel's Revenge with $\pi=\mathrm{id}$ & 78.5 $\pm$ 1.7 & 70.0 $\pm$ 3.6 & 0.350 $\pm$ 0.006 \\
Fictional (Bichsel's Revenge) & \textbf{80.8 $\pm$ 2.0} & \textbf{75.1 $\pm$ 1.8} & \textbf{0.374 $\pm$ 0.011} \\
\bottomrule
\end{tabular}
\end{table}

\Cref{tab:ablation-permutation} shows that the random permutation yields higher OOD accuracy and higher estimated epiplexity than the identity permutation with the same statement format.
A rewriting that does not preserve factual content thus performs at least as well as its factual counterpart.

\end{document}